\documentclass[10pt,twocolumn,letterpaper]{article}

\usepackage{cvpr}              

\usepackage{cuted} 

\usepackage{currfile} 

\usepackage{caption} 
\definecolor{cvprblue}{rgb}{0.21,0.49,0.74}
\usepackage[pagebackref,breaklinks,colorlinks,allcolors=cvprblue]{hyperref}
\usepackage{booktabs}
\usepackage{graphicx}
\usepackage{multirow}
\usepackage{xcolor}
\usepackage{colortbl}
\usepackage{tabularx}
\usepackage{algorithm}
\usepackage{algpseudocode}
\definecolor{DirMambaBest}{HTML}{FFC7CE}
\definecolor{DirMambaSecond}{HTML}{DFE8FE}
\newcommand{\dirbest}[1]{\cellcolor{DirMambaBest}#1}
\newcommand{\dirsecond}[1]{\cellcolor{DirMambaSecond}#1}

\def\confName{CVPR}
\def\confYear{2027}

\title{DirMamba: Structure-Guided Directional Mamba with Uncertainty Cues for All-in-One Image Restoration}

\author{%
  Qifan Li$^{1}$\footnotemark[1] \quad Binbin Song$^{1}$\thanks{Co-first author.\quad $^{\dagger}$Corresponding author.} \quad
  Yuchen Li$^{1}$ \quad Yi Zheng$^{1}$\\
  Kanglin Ning$^{1}$ \quad Yuhuan Lu$^{2}$ \quad
  Jiantao Zhou$^{3}$ \quad Xiaopeng Fan$^{1,\dagger}$\\[4pt]
  {\small $^{1}$Harbin Institute of Technology} \quad
  {\small $^{2}$Macao Polytechnic University} \quad
  {\small $^{3}$University of Macau}\\[3pt]
}

\begin{document}
\maketitle
\begin{abstract}
All-in-one image restoration aims to recover the underlying clean images from inputs affected by different degradation types or their mixtures using a unified model. Existing work focuses on degradation-type modeling and degradation-aware architecture design. However, the importance of preserving the directionality of local textures and recovering global background contours is overlooked. To address these issues, we present DirMamba, a structure-guided directional Mamba framework with uncertainty supervision. First, we use structure tensors to dynamically and explicitly select intra-patch scan directions, encouraging Mamba state propagation along the estimated local texture directions. Second, we adaptively organize inter-patch traversal with a greedy algorithm guided by structural affinity scores, facilitating context aggregation along global background contours. Third, to support reliable structural feature refinement across regions, we introduce an uncertainty-supervised gating mechanism that regularizes feature learning with spatially varying uncertainty in intermediate reconstructions. Extensive experiments demonstrate that DirMamba achieves state-of-the-art performance on multiple all-in-one image restoration benchmarks. The source code is available at: \url{https://github.com/QifanLi-vilab/DirMamba}.
\end{abstract}    
\section{Introduction}
\label{sec:intro}

Image restoration aims to recover high-quality images from degraded observations and supports downstream vision tasks in applications such as autonomous driving~\cite{autonomous_driving}, remote sensing~\cite{remote_sensing}, and medical imaging~\cite{medical_imaging}. Advances in deep learning have improved restoration performance in task-specific settings~\cite{restormer,nafnet,bin1, FFTformer,routewinformer,MSPFN,DRSformer,MSBDN,bin4,DehazeFormer,CycleISP,bin2,bin3}, where a separate model is typically trained for each degradation type. However, applying these models to real-world images remains challenging because degradation type and severity depend on environmental and imaging conditions, with multiple degradations sometimes coexisting in a single image. These challenges motivate All-in-One (AiO) image restoration, in which a unified model handles diverse degradation types and their mixtures.

\begin{figure}[!t]
    \centering
    \includegraphics[width=\linewidth]{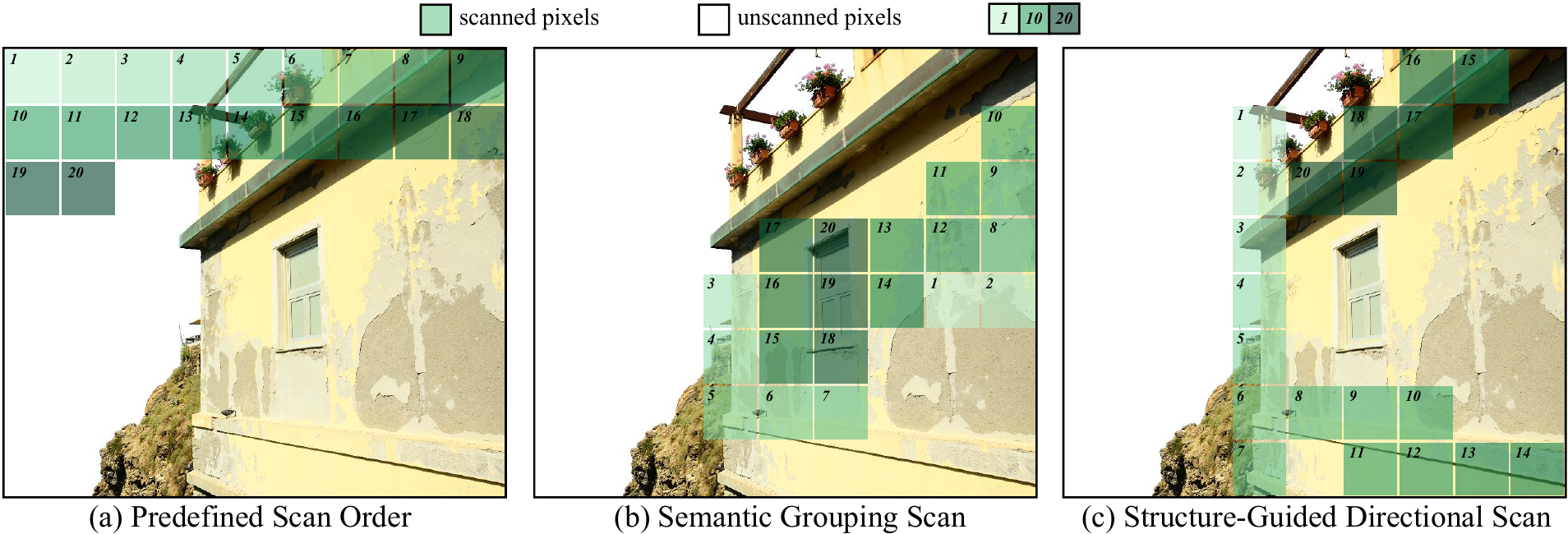}
    \caption{(a) Fixed scan paths cut across local texture directions, and using multiple paths adds computation and can introduce redundancy. (b) Semantic grouping overlooks local textures and splits continuous background contours across groups. (c) DirMamba aligns intra-patch scans with local texture directions and links patches along background contours to propagate context across regions.}
    \label{fig:moti_pdf}
    \vspace{-28pt}
\end{figure}

Existing AiO approaches have adopted diverse strategies to enhance effectiveness and generality. To learn distinct latent degradation representations while capturing image priors shared across tasks, contrastive learning is used to derive embeddings that modulate feature processing within a shared restoration network~\cite{airnet,RCOT}. Building on advances in Mixture-of-Experts (MoE) architectures that enable the adaptive integration of implicitly learned degradation patterns, restoration methods handle heterogeneous degradations through input-dependent routing among specialized experts~\cite{MEASNet,moceir}. To explicitly distinguish degradation types and guide the network to apply tailored corrections, prompt-based approaches~\cite{promptIR,MPerceiver} use input-conditioned prompts as degradation-type control signals to guide reconstruction within a shared backbone. However, these approaches primarily focus on degradation modeling, overlooking the importance of preserving the directionality of local textures and  the recovery of  global background contours.

Achieving these two goals calls for context propagation within and across spatial regions. Channel-wise Transformer backbones~\cite{restormer}, commonly used in AiO image restoration, offer limited direct interaction between distant spatial locations. To capture long-range spatial dependencies while maintaining computational efficiency, Mamba~\cite{mamba} offers a promising solution through its selective-scan mechanism, which propagates hidden states along a specified spatial traversal with linear complexity. However, preserving the directionality of local textures and recovering global background contours remain challenging for existing Mamba-based restoration methods. First, representative methods~\cite{mambairv1,EAMamba,MaIR} serialize 2D features using multiple predefined scan orders. Since local texture directions vary across locations within an image, fixed scan paths cannot consistently align with them, limiting these methods' ability to model local textures. Processing multiple scan sequences can also increase computational cost and introduce redundant information. Second, MambaIRv2~\cite{mambairv2} reorders spatial features by semantic group to facilitate interaction between spatially distant but related pixels. Nevertheless, this reordering can separate spatial neighbors and disrupt local texture coherence. Third, long-range memory decay in Mamba can weaken interactions between tokens that are far apart in the scan sequence, even when the corresponding regions lie along the same background structure contours.

To address these challenges, we present DirMamba, a directional Mamba framework that integrates structural guidance with uncertainty supervision for AiO image restoration. As illustrated in ~\Cref{fig:moti_pdf}, multiple predefined paths and learned semantic grouping overlook the directionality of local textures and  the recovery of  global background contours, whereas DirMamba guides context propagation along local texture directions and global background contours. Specifically, to align the scan order with local texture directions, we use local structure tensors to dynamically and explicitly select an intra-patch scan mode, encouraging Mamba state propagation along the estimated texture directions. To recover global background contours across regions, we adaptively determine the inter-patch traversal using a greedy algorithm guided by structural affinity scores, facilitating context aggregation across structurally related patches. To support reliable structural feature refinement, we introduce an uncertainty-supervised gating mechanism that uses spatially varying uncertainty in intermediate reconstructions to regularize feature learning. Extensive experiments demonstrate that DirMamba achieves state-of-the-art performance on multiple AiO benchmarks.

\begin{figure*}[!t]
    \centering
    \includegraphics[width=\textwidth]{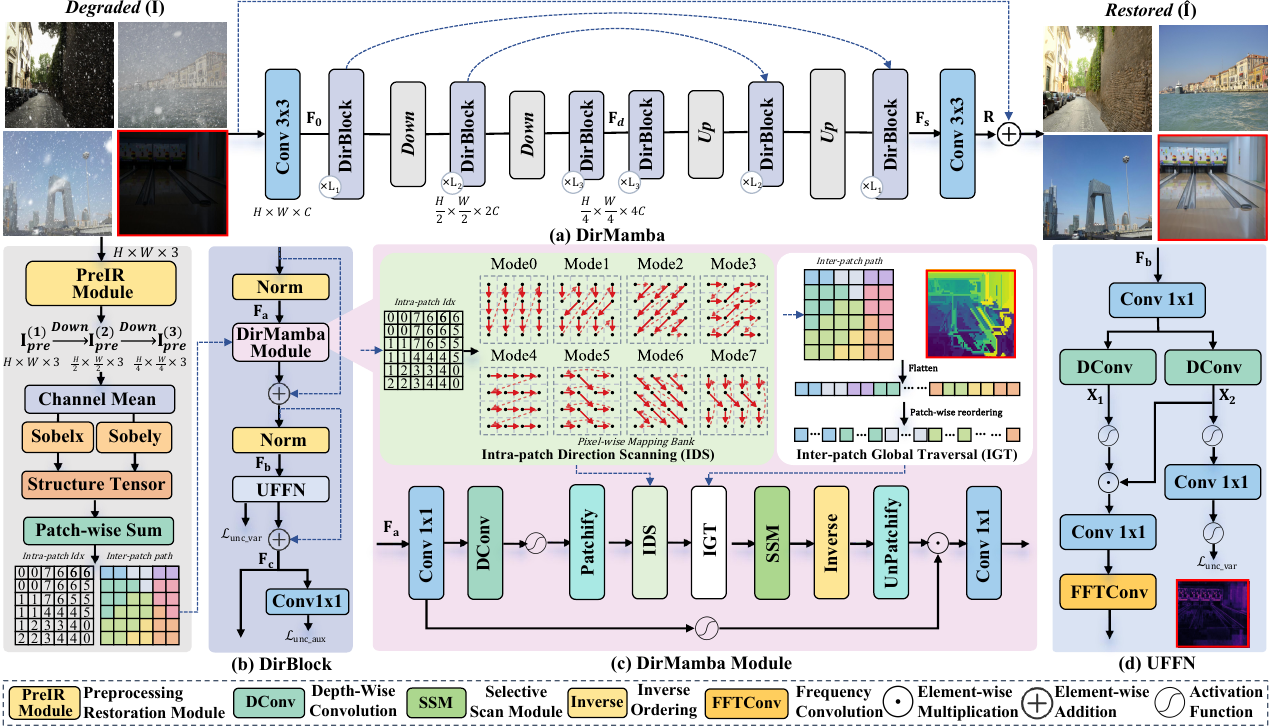}
    \caption{Overview of the proposed framework. (a) DirMamba adopts a symmetric three-scale U-shaped encoder--decoder with stacked DirBlocks at each scale. Each (b) DirBlock combines the (c) DirMamba Module and the (d) Uncertainty-Gated Feed-Forward Network (UFFN). The DirMamba Module uses Intra-patch Direction Scanning (IDS) for local texture modeling and Inter-patch Global Traversal (IGT) for global background contour recovery. In addition, UFFN supports reliable structural feature refinement across regions.}
    \label{fig:arch_pdf}
    \vspace{-24pt}
\end{figure*}

Our main contributions are as follows:
\begin{itemize}
\item[$\bullet$] 
We propose DirMamba, a structure-guided directional Mamba framework that dynamically and explicitly selects intra-patch scan directions based on local structure tensors to preserve local texture directionality and adaptively determines the inter-patch traversal using structural affinity scores to recover global background contours. 

\item[$\bullet$]
We introduce an uncertainty-supervised gating mechanism that regularizes feature learning with spatially varying uncertainty in intermediate reconstructions, supporting reliable structural feature refinement.

\item[$\bullet$] 
Extensive experiments demonstrate that DirMamba achieves state-of-the-art performance on multiple AiO image restoration benchmarks.
\end{itemize}

\section{Related Work}
\label{sec:related}
 \textbf{All-in-One Image Restoration.} All-in-one image restoration aims to handle diverse degradations within a single unified model~\cite{idr,transweather,uprestorer,vlunet,dfpir,mpmf}. To enable blind restoration without explicit task labels, AirNet~\cite{airnet} utilizes contrastive learning to extract discriminative degradation representations. Extending toward conditional guidance, DA-CLIP~\cite{daclip} leverages vision-language priors for multi-task reconstruction. Moving beyond spatial-domain modulation, AdaIR~\cite{adair} decouples low-frequency and high-frequency components to perform adaptive bidirectional spectral modulation. Recently, MIRAGE~\cite{MIRAGE} employs channel-wise functional decomposition with manifold regularization, and VIVNet~\cite{vivnet} emulates human visual mechanisms via lightweight operators to build an efficient unified baseline. BaryIR~\cite{BaryIR} aligns degraded features within a continuous Wasserstein barycenter space to orthogonally disentangle scene content from degradation residuals. Unlike these works, DirMamba introduces structure-guided directional Mamba to explicitly steer context propagation along local texture directions and global structural contours.

\textbf{Mamba-Based Image Restoration.}
To capture long-range spatial dependencies efficiently in high-resolution images, recent restoration methods~\cite{freqmamba,m2restore,fouriermamba} have adopted Mamba~\cite{mamba}, whose selective scan has a computational cost that grows linearly with the number of spatial tokens. To preserve spatial locality and continuity when unfolding image features, MaIR~\cite{MaIR} uses nested S-shaped paths within and across stripes. To broaden directional coverage while controlling scan cost, EAMamba~\cite{EAMamba} distributes horizontal, vertical, and diagonal scans across channel groups. To strengthen interactions between distant but similar pixels, MambaIRv2~\cite{mambairv2} groups semantically similar pixels into contiguous segments of the scan sequence. To concentrate computation on complex textures, TAMambaIR~\cite{TAMambaIR} uses patch variance to prioritize texture-rich regions and modulate state transitions. To guide propagation with structure, DirMamba dynamically and explicitly selects intra-patch scan directions from local structure tensors, preserving local texture directions, and adaptively determines the inter-patch traversal order using structural affinity scores, supporting global background contour recovery.

\section{Method}
\label{sec:method}

\subsection{Overall Pipeline}
As shown in \Cref{fig:arch_pdf}(a), DirMamba adopts a symmetric three-scale U-shaped encoder-decoder to recover clean images from degraded inputs. Since the directionality of local texture helps maintain the alignment and continuity of fine texture elements and recovering global background contours helps retain the shapes and spatial layout of scene structures, we use two structural cues to guide AiO image restoration. Given a degraded image $\textbf{I}\in \mathbb{R}^{H\times W\times 3}$, we use a preprocessing restoration module (PreIR)~\cite{vivnet} to reduce the influence of degradation on the estimation of both structural prior maps. In the restoration backbone, a $3\times 3$ convolution extracts shallow features $\textbf{F}_0\in \mathbb{R}^{H\times W\times C}$ directly from $\textbf{I}$. At each downsampling step, the encoder halves the spatial dimensions and doubles the number of channels. The decoder reverses this progression and adds the corresponding encoder features to the upsampled features through skip connections. Both the encoder and decoder use stacks of DirBlocks at each scale. As shown in \Cref{fig:arch_pdf}(b), each DirBlock comprises a DirMamba Module followed by an Uncertainty-Gated Feed-Forward Network (UFFN). The DirMamba Module uses the two structural prior maps to guide state propagation along local texture directions within patches and to promote context aggregation along global background contours. The UFFN then refines the resulting features to support reliable recovery of image structures across regions with varying reconstruction uncertainty. Finally, a $3\times 3$ convolution predicts an image residual $\textbf{R}$ from the full-resolution decoder features $\textbf{F}_s$. We add this residual to the degraded input $\textbf{I}$ to obtain the restored image $\hat{\textbf{I}}=\textbf{I}+\textbf{R}$.

\subsection{DirMamba Module}
\label{sec:dirmamba_module}
Existing AiO image restoration methods often overlook the need to preserve the directionality of local textures and recover global background contours. High-frequency details, such as rapid intensity variations in fine textures and across sharp boundaries, can exhibit spatial coherence along the corresponding texture directions or contours. This coherence motivates context aggregation along local texture directions within patches and along background contours across patches to recover details disrupted by degradation. 

\textbf{Multi-Scale Structure Tensor Estimation.} To extract structural cues for determining intra-patch scan directions and the inter-patch traversal order, we first construct a three-scale image pyramid from the full-resolution output of the frozen PreIR Module using two successive $2\times$ nearest-neighbor downsampling steps. At the scale $i$, we average the RGB channels and then apply horizontal and vertical Sobel filters to obtain the horizontal and vertical gradient maps $G_x^{(i)}$ and $G_y^{(i)}$. We then patchify each gradient map into non-overlapping $p\times p$ patches. For each patch region $\mathcal{P}$, we sum the outer products of the pixel gradients to obtain the structure tensor:
\begin{equation}
    J_{\mathcal{P}}^{(i)} = \sum_{q \in \mathcal{P}}
    \begin{bmatrix}
        (G_x^{(i)}(q))^2 & G_x^{(i)}(q)G_y^{(i)}(q) \\
        G_x^{(i)}(q)G_y^{(i)}(q) & (G_y^{(i)}(q))^2
    \end{bmatrix},
    \label{eq:structure_tensor}
\end{equation}
where $q$ indexes the pixels in $\mathcal{P}$.

As shown in \Cref{fig:arch_pdf}(c), the DirMamba Module projects the normalized input feature $\textbf{F}_a$ at the scale $i$ using a $1\times 1$ convolution and splits the result into a scan branch and a gating branch. The scan branch applies a $3\times 3$ depthwise convolution followed by GELU. We then patchify the resulting feature map into non-overlapping $p \times p$ patches $\textbf{X}^{(i)}_\mathcal{P}$. 

\textbf{Intra-Patch Direction Scanning (IDS).} Preserving the directionality of local textures in the scan sequence helps recover their high-frequency details. A fixed scan path that cuts across texture lines can interleave their feature responses, obscuring the directional organization of fine-scale variations. IDS therefore dynamically and explicitly selects a scan mode for each patch based on its estimated texture direction. Given the structure tensor $J_\mathcal{P}^{(i)}$ for feature patch $\textbf{X}^{(i)}_\mathcal{P}$, we estimate the dominant gradient direction~\cite{theta} $\theta^{(i)}_\mathcal{P}$ and assign it to one of eight equally spaced angular bins. The direction and its bin index $b^{(i)}_\mathcal{P}$ are given by:
\begin{equation}
\begin{aligned}
   \theta_\mathcal{P}^{(i)}
    &= \left[
        \frac{1}{2}\operatorname{atan2}\!\left(
            2[J_\mathcal{P}^{(i)}]_{1,2},
            [J_\mathcal{P}^{(i)}]_{1,1} - [J_\mathcal{P}^{(i)}]_{2,2}
        \right)
    \right] \bmod \pi, \\
    b_\mathcal{P}^{(i)}
    &= \left\lfloor
        \frac{\theta_\mathcal{P}^{(i)} + \pi/16}{\pi/8}
    \right\rfloor \bmod 8.
\end{aligned}
\label{eq:direction_quantization}
\end{equation}
Here, $[J_\mathcal{P}^{(i)}]_{r,c}$ denotes the entry in row $r$ and column $c$ of the structure tensor defined in Eq.~\eqref{eq:structure_tensor}. $\operatorname{atan2}$ and $\lfloor \cdot \rfloor$ denote the 2-argument arctangent and floor operations, respectively. As shown in \Cref{fig:arch_pdf}(c), the pixel-wise mapping bank contains eight scan modes with nominal axes evenly spaced over $[0,\pi)$. For each patch $\textbf{X}^{(i)}_{\mathcal{P}}$, gradient bin $b_{\mathcal{P}}^{(i)}$ selects the scan mode whose axis is nearly perpendicular to the quantized gradient direction. The selected mode orders the $p^2$ pixels in $\textbf{X}^{(i)}_{\mathcal{P}}$ line by line before inter-patch traversal.

\textbf{Inter-Patch Global Traversal (IGT).} 
To aggregate context along global background contours, IGT favors transitions between patches likely to lie on the same contour. Neighboring patches along a contour tend to exhibit similar local textures that align with the displacement between them. We capture these cues in \textit{structural affinity scores} on the directed edges $\mathcal{P}\rightarrow\mathcal{Q}$ of a sparse eight-neighbor graph. The graph allows the scan to follow contour continuations across both edge- and corner-adjacent patches. A greedy traversal (details in \textit{Suppl.}) uses these scores as edge weights to favor high-affinity transitions when building the global patch order. To compute these scores, we derive a normalized structural descriptor $\mathbf{z}_{\mathcal{P}}^{(i)}$ and a double-angle texture direction vector $\mathbf{t}_{\mathcal{P}}^{(i)}$ for each patch $\mathcal{P}$ as
\begin{equation}
\begin{aligned}
\mathbf{z}_{\mathcal{P}}^{(i)}
&= \operatorname{Norm}_{\varepsilon_z}\!\left(
    \bigl([J_{\mathcal{P}}^{(i)}]_{1,1},
          \sqrt{2}[J_{\mathcal{P}}^{(i)}]_{1,2},
          [J_{\mathcal{P}}^{(i)}]_{2,2}\bigr)^{\top}
    \right), \\
\mathbf{t}_{\mathcal{P}}^{(i)}
&= -\operatorname{Norm}_{\varepsilon_t}\!\left(
    \bigl([J_{\mathcal{P}}^{(i)}]_{1,1}
          - [J_{\mathcal{P}}^{(i)}]_{2,2},
          2[J_{\mathcal{P}}^{(i)}]_{1,2}\bigr)^{\top}
    \right).
\end{aligned}
\label{eq:patch_descriptors}
\end{equation}
Here, $\operatorname{Norm}_{\varepsilon}(\textbf{u})=\textbf{u}/\operatorname{max}(\|\textbf{u}\|_2,\varepsilon)$ denotes $\ell_2$ normalization with a minimum denominator of $\varepsilon>0$ for numerical stability. The negative sign in $\textbf{t}_\mathcal{P}^{(i)}$ encodes the texture axis perpendicular to the dominant gradient. We use the doubled-angle representation for the displacement $(\Delta x,\Delta y)$ from $\mathcal{P}$ to $\mathcal{Q}$ on the patch grid:
\begin{equation}
    \textbf{d}_{\mathcal{P},\mathcal{Q}}^{(i)} =
    \frac{\left((\Delta x)^2 - (\Delta y)^2,\; 2\Delta x\,\Delta y\right)^{\top}}
         {(\Delta x)^2 + (\Delta y)^2}.
    \label{eq:relative_direction}
\end{equation}
Let $\mathbf{e}_{\mathcal{P},\mathrm{out}}^{(i)}$ and $\mathbf{e}_{\mathcal{Q},\mathrm{in}}^{(i)}$ denote the feature-grid coordinates of the last position in the IDS sequence of $\mathcal{P}$ and the first position in that of $\mathcal{Q}$, respectively. We define the \textit{structural affinity score} for the transition $\mathcal{P}\rightarrow\mathcal{Q}$ as:
\begin{equation}
\begin{aligned}
    s_{\mathcal{P}\to \mathcal{Q}}^{(i)}
    &= \lambda_s (\textbf{z}_\mathcal{P}^{(i)})^\top
       \textbf{z}_\mathcal{Q}^{(i)} \quad + \lambda_a \left[
        1 + \frac{(\textbf{t}_\mathcal{P}^{(i)} + \textbf{t}_\mathcal{Q}^{(i)})^\top
                    \textbf{d}_{\mathcal{P},\mathcal{Q}}^{(i)}}{2}
    \right] \\
    &\quad + \lambda_c (\textbf{t}_\mathcal{P}^{(i)})^\top
        \textbf{t}_\mathcal{Q}^{(i)}
        - \lambda_e
        \frac{\lVert \textbf{e}_{\mathcal{P},\mathrm{out}}^{(i)} -
                     \textbf{e}_{\mathcal{Q},\mathrm{in}}^{(i)} \rVert_2}{p}.
\end{aligned}
\label{eq:structural_affinity}
\end{equation}
Here, $\lambda_s$, $\lambda_a$, $\lambda_c$, and $\lambda_e$ weight the four terms, respectively. The first three terms reward structural similarity, alignment of both texture axes with the inter-patch displacement, and agreement between the two texture axes, respectively. The last term penalizes the distance between successive scan endpoints, normalized by the patch side length $p$. Starting from the top-left patch, the greedy traversal moves to the highest-scoring unvisited neighbor at each step and records the patch indices in visit order. If the current patch has no unvisited neighbors, the traversal resumes at the first remaining patch in a fixed serpentine order. 

As shown in \Cref{fig:arch_pdf}(c), we flatten the 2D patch grid into a list of patch sequences, reorder the list according to the traversal indices, and concatenate the sequences while preserving the IDS order within each patch. We pass the resulting sequence through the SSM~\cite{mamba} and then apply inverse ordering to restore the original inter-patch and intra-patch orders. We unpatchify the result into a 2D feature map and then multiply it element-wise by the activated features from the gating branch. A final $1\times 1$ convolution projects the gated features back to the input channel dimension.

\subsection{Uncertainty Gated Feed-Forward}
To further support reliable structural feature refinement across regions, we apply uncertainty supervision to the gating branch. Texture directions estimated from the PreIR Module's output can be inaccurate due to degradation that remains in the result, so we introduce uncertainty estimation to help mitigate the impact of these errors. As shown in \Cref{fig:arch_pdf}(d), we project the normalized input features $\mathbf{F}_b$ with a $1\times 1$ convolution and split the result into two branches. A $3\times3$ depthwise convolution in each branch yields the feature tensor $\mathbf{X}_{1}$ and the gate $\mathbf{X}_{2}$. We multiply $\text{GELU}(\mathbf{X}_1)$ element-wise by the gate $\mathbf{X}_2$ and then pass the gated features through a $1\times 1$ convolution followed by a multi-head frequency convolution~\cite{fftconv}. During training, we use $\mathbf{X}_2$ to predict a spatially varying log error scale $\mathbf{v}$ for each RGB channel:
\begin{equation}
\mathbf{v} =
\log\!\left(
    \operatorname{Softplus}\!\left(
        \operatorname{Conv}_{1\times 1}\!\left(
            \operatorname{ELU}(\mathbf{X}_2)
        \right)
    \right) + 10^{-4}
\right).
\end{equation}
As shown in \Cref{fig:arch_pdf}(b), a $1\times1$ convolution predicts an RGB residual $\textbf{R}_\text{aux}^{(i)}$ from the DirBlock output $\mathbf{F}_c$. We add the residual to the degraded input $\mathbf{I}^{(i)}$, downsampled to scale $i$ as needed, to obtain the auxiliary reconstruction $\hat{\mathbf{I}}_{\text{aux}}^{(i)}=\mathbf{R}_{\text{aux}}^{(i)}+\mathbf{I}^{(i)}$. The auxiliary reconstruction loss $\mathcal{L}_{\text{unc\_aux}}$ supervises this reconstruction, and the uncertainty loss $\mathcal{L}_{\text{unc\_var}}$ supervises the gate through $\mathbf{v}$.

\subsection{Loss Function}
We train DirMamba with a composite loss $\mathcal{L}_{\text{total}}$ defined as
\begin{equation}
\mathcal{L}_{\text{total}}
= \mathcal{L}_{\text{pix}}
+ \lambda_{\text{fft}}\mathcal{L}_{\text{fft}}
+ \lambda_{\text{aux}}\mathcal{L}_{\text{unc\_aux}}
+ \lambda_{\text{unc}}\mathcal{L}_{\text{unc\_var}}.
\end{equation}
Here, $\mathcal{L}_{\text{pix}}$ and $\mathcal{L}_{\text{fft}}$ denote the pixel and frequency losses on the final restored image, respectively. Uncertainty supervision comprises an auxiliary reconstruction term $\mathcal{L}_{\text{unc\_aux}}$ and an
uncertainty estimation term $\mathcal{L}_{\text{unc\_var}}$. The coefficients $\lambda_{\text{fft}},\lambda_{\text{aux}},\lambda_{\text{unc}}$ weight the corresponding loss terms. Given the restored image $\hat{\mathbf{I}}$ and the clean target $\mathbf{T}$, we compute
\begin{equation}
\begin{aligned}
\mathcal{L}_{\text{pix}}
&= \bigl\lvert \hat{\mathbf{I}}-\mathbf{T}\bigr\rvert , \\
\mathcal{L}_{\text{fft}}
&= \bigl\lvert \operatorname{FFT}(\hat{\mathbf{I}})-\operatorname{FFT}(\mathbf{T})\bigr\rvert.
\end{aligned}
\end{equation}
Here, $\operatorname{FFT}(\cdot)$ applies a 2D Fourier transform and stacks the real and imaginary parts, and $|\cdot|$ denotes the mean absolute value. For each DirBlock at the scale $i$, we downsample $\mathbf{T}$ as needed to obtain a shared target $\mathbf{T}^{(i)}$ at the resolution of $\hat{\mathbf{I}}_{\text{aux}}^{(i)}$. Following~\cite{uncer}, we define $\mathcal{L}_{\text{unc\_aux}}$ and $\mathcal{L}_{\text{unc\_var}}$ as
\begin{equation}
\begin{aligned}
\mathcal{L}_{\text{unc\_aux}}
&= \bigl\lvert
   \hat{\mathbf{I}}_{\text{aux}}^{(i)}-\mathbf{T}^{(i)}
   \bigr\rvert,\\
\mathcal{L}_{\text{unc\_var}}
&= \bigl\lvert
   (\hat{\mathbf{I}}_{\text{aux}}^{(i)}-\mathbf{T}^{(i)})
   \odot\exp(-\mathbf{v})
   \bigr\rvert + 2\operatorname{Mean}(\mathbf{v}).
\end{aligned}
\end{equation}
Here, $\operatorname{Mean}(\cdot)$ denotes the arithmetic mean, and $2\operatorname{Mean}(\mathbf{v})$ serves as a penalty term. We average each term over DirBlocks within each stage and then across stages before computing $\mathcal{L}_{\text{total}}$.
\begin{table*}[!t]
\centering
\caption{Quantitative comparison in the three-task AiO setting. The best and second-best performances for each metric are highlighted with {\setlength{\fboxsep}{1pt}%
   \colorbox{DirMambaBest}{Red} and
   \colorbox{DirMambaSecond}{Blue}} backgrounds, respectively.}
\label{tab:three-task}
\footnotesize
\setlength{\tabcolsep}{2pt}
\renewcommand{\arraystretch}{1}
\setlength{\aboverulesep}{1pt}
\setlength{\belowrulesep}{1pt}

\begin{tabularx}{\textwidth}{%
  @{\hspace{4pt}} l c
  *{12}{>{\centering\arraybackslash}X}
  @{\hspace{4pt}}}
\toprule
\multirow{3}{*}{\textbf{Method}}
    & \multirow{3}{*}{\textbf{Venue}}
    & \multicolumn{2}{c}{\textbf{Dehazing}}
    & \multicolumn{2}{c}{\textbf{Deraining}}
    & \multicolumn{6}{c}{\textbf{Denoising on BSD68}}
    & \multicolumn{2}{c}{\multirow{2}{*}{\textbf{Average}}}
    \\[-1pt]
    & & \multicolumn{2}{c}{\textbf{SOTS}}
      & \multicolumn{2}{c}{\textbf{Rain100L}}
      & \multicolumn{2}{c}{$\sigma=15$}
      & \multicolumn{2}{c}{$\sigma=25$}
      & \multicolumn{2}{c}{$\sigma=50$}
      & \multicolumn{2}{c}{} \\
\cmidrule(lr){3-4}\cmidrule(lr){5-6}
\cmidrule(lr){7-8}\cmidrule(lr){9-10}\cmidrule(lr){11-12}
\cmidrule(lr){13-14}
    & & \textbf{PSNR} & \textbf{SSIM}
      & \textbf{PSNR} & \textbf{SSIM}
      & \textbf{PSNR} & \textbf{SSIM}
      & \textbf{PSNR} & \textbf{SSIM}
      & \textbf{PSNR} & \textbf{SSIM}
      & \textbf{PSNR} & \textbf{SSIM} \\
\midrule
Restormer~\cite{restormer} & CVPR'22
    & 27.78 & 0.958 & 33.78 & 0.958
    & 33.72 & 0.930 & 30.67 & 0.865 & 27.63 & 0.792
    & 30.75 & 0.901 \\
AirNet~\cite{airnet} & CVPR'22
    & 27.94 & 0.962 & 34.90 & 0.967
    & 33.92 & 0.933 & 31.26 & 0.888 & 28.00 & 0.797
    & 31.20 & 0.910 \\
PromptIR~\cite{promptIR} & NeurIPS'23
    & 30.58 & 0.974 & 36.37 & 0.972
    & 33.98 & 0.933 & 31.31 & 0.888 & 28.06 & 0.799
    & 32.06 & 0.913 \\
MambaIR~\cite{mambairv1} & ECCV'24
    & 29.57 & 0.970 & 35.42 & 0.969
    & 33.88 & 0.931 & 30.95 & 0.874 & 27.74 & 0.793
    & 31.51 & 0.907 \\
InstructIR~\cite{instructir} & ECCV'24
    & 30.22 & 0.959 & 37.98 & 0.978
    & 34.15 & 0.933 & 31.52 & 0.890 & \dirsecond{28.30} & 0.804
    & 32.43 & 0.913 \\
AdaIR~\cite{adair} & ICLR'25
    & 31.06 & 0.980 & 38.64 & 0.983
    & 34.12 & 0.935 & 31.45 & 0.892 & 28.19 & 0.802
    & 32.69 & 0.918 \\
MoCE-IR~\cite{moceir} & CVPR'25
    & 31.34 & 0.979 & 38.57 & \dirsecond{0.984}
    & 34.11 & 0.932 & 31.45 & 0.888 & 28.18 & 0.800
    & 32.73 & 0.917 \\
MEASNet~\cite{MEASNet} & TCSVT'25
    & 31.61 & 0.981 & \dirsecond{39.00} & \dirbest{0.985}
    & 34.12 & 0.935 & 31.46 & 0.892 & 28.19 & 0.803
    & 32.85 & 0.919 \\
Perceive-IR\cite{perceiveir} & TIP'26
    & 30.87 & 0.975 & 38.29 & 0.980
    & 34.13 & 0.934 & 31.53 & 0.890 & \dirbest{28.31} & 0.804
    & 32.63 & 0.917 \\
VIVNet~\cite{vivnet} & TPAMI'26
    & \dirsecond{32.19} & \dirsecond{0.982} & 38.47 & 0.983
    & \dirsecond{34.16} & \dirsecond{0.936}
    & 31.50 & \dirsecond{0.893} & 28.24 & \dirsecond{0.806}
    & \dirsecond{32.91} & \dirsecond{0.920} \\
MIRAGE~\cite{MIRAGE} & ICLR'26
    & 31.86 & 0.981 & 38.94 & \dirbest{0.985}
    & 34.12 & 0.935 & 31.46 & 0.891 & 28.19 & 0.803
    & \dirsecond{32.91} & 0.919 \\
BaryIR~\cite{BaryIR} & TPAMI'26
    & 31.40 & 0.980 & \dirbest{39.02} & \dirbest{0.985}
    & \dirsecond{34.16} & 0.935 & \dirsecond{31.54} & 0.892
    & 28.25 & 0.802 & 32.86 & 0.919 \\
\midrule
\textbf{DirMamba} & -
    & \dirbest{33.73} & \dirbest{0.986} & 38.74 & \dirsecond{0.984}
    & \dirbest{34.20} & \dirbest{0.937} & \dirbest{31.55} & \dirbest{0.895}
    & \dirbest{28.31} & \dirbest{0.808} & \dirbest{33.31} & \dirbest{0.922} \\
\bottomrule
\end{tabularx}
\vspace{-12pt}
\end{table*}

\begin{table*}[!t]
\vspace{-4pt}
\centering
\caption{Quantitative comparison in the five-task AiO setting.
The best and second-best performances for each metric are highlighted with
{\setlength{\fboxsep}{1pt}%
  \colorbox{DirMambaBest}{Red} and
  \colorbox{DirMambaSecond}{Blue}} backgrounds, respectively.}
\label{tab:five-task}
\footnotesize
\setlength{\tabcolsep}{2pt}
\renewcommand{\arraystretch}{1}
\setlength{\aboverulesep}{1pt}
\setlength{\belowrulesep}{1pt}

\begin{tabularx}{\textwidth}{%
  @{\hspace{4pt}} l c
  *{12}{>{\centering\arraybackslash}X}
  @{\hspace{4pt}}}
\toprule
\multirow{3}{*}{\textbf{Method}}
    & \multirow{3}{*}{\textbf{Venue}}
    & \multicolumn{2}{c}{\textbf{Dehazing}}
    & \multicolumn{2}{c}{\textbf{Deraining}}
    & \multicolumn{2}{c}{\textbf{Denoising}}
    & \multicolumn{2}{c}{\textbf{Deblurring}}
    & \multicolumn{2}{c}{\textbf{Low-Light}}
    & \multicolumn{2}{c}{\multirow{2}{*}{\textbf{Average}}}
    \\[-1pt]
    & & \multicolumn{2}{c}{\textbf{SOTS}}
      & \multicolumn{2}{c}{\textbf{Rain100L}}
      & \multicolumn{2}{c}{\textbf{BSD68} ($\sigma=25$)}
      & \multicolumn{2}{c}{\textbf{GoPro}}
      & \multicolumn{2}{c}{\textbf{LOL}}
      & \multicolumn{2}{c}{} \\
\cmidrule(lr){3-4}\cmidrule(lr){5-6}\cmidrule(lr){7-8}
\cmidrule(lr){9-10}\cmidrule(lr){11-12}\cmidrule(lr){13-14}
    & & \textbf{PSNR} & \textbf{SSIM}
      & \textbf{PSNR} & \textbf{SSIM}
      & \textbf{PSNR} & \textbf{SSIM}
      & \textbf{PSNR} & \textbf{SSIM}
      & \textbf{PSNR} & \textbf{SSIM}
      & \textbf{PSNR} & \textbf{SSIM} \\
\midrule
Restormer~\cite{restormer} & CVPR'22
    & 24.09 & 0.927 & 34.81 & 0.962
    & \dirsecond{31.49} & 0.884 & 27.22 & 0.829 & 20.41 & 0.806
    & 27.60 & 0.881 \\
AirNet~\cite{airnet} & CVPR'22
    & 21.04 & 0.884 & 32.98 & 0.951
    & 30.91 & 0.882 & 24.35 & 0.781 & 18.18 & 0.735
    & 25.49 & 0.846 \\
PromptIR~\cite{promptIR} & NeurIPS'23
    & 26.54 & 0.949 & 36.37 & 0.970
    & 31.47 & 0.886 & 28.71 & 0.881 & 22.68 & 0.832
    & 29.15 & 0.904 \\
MambaIR~\cite{mambairv1} & ECCV'24
    & 25.81 & 0.944 & 36.55 & 0.971
    & 31.41 & 0.884 & 28.61 & 0.875 & 22.49 & 0.832
    & 28.97 & 0.901 \\
InstructIR~\cite{instructir} & ECCV'24
    & 27.10 & 0.956 & 36.84 & 0.973
    & 31.40 & 0.887 & 29.40 & 0.886 & 23.00 & 0.836
    & 29.55 & 0.907 \\
AdaIR~\cite{adair} & ICLR'25
    & 30.53 & 0.978 & 38.02 & 0.981
    & 31.35 & 0.889 & 28.12 & 0.858 & 23.00 & 0.845
    & 30.20 & 0.910 \\
MoCE-IR~\cite{moceir} & CVPR'25
    & 30.48 & 0.974 & 38.04 & 0.982
    & 31.34 & 0.887 & \dirsecond{30.05} & \dirsecond{0.899}
    & 23.00 & 0.852 & 30.58 & \dirsecond{0.919} \\
MEASNet~\cite{MEASNet} & TCSVT'25
    & 31.05 & 0.980 & 38.32 & 0.982
    & 31.40 & 0.888 & 29.41 & 0.890 & 23.00 & 0.845
    & 30.64 & 0.917 \\
Perceive-IR\cite{perceiveir} & TIP'26
    & 28.19 & 0.964 & 37.25 & 0.977
    & 31.44 & 0.887 & 29.46 & 0.886 & 22.88 & 0.833
    & 29.84 & 0.909 \\
VIVNet~\cite{vivnet} & TPAMI'26
    & \dirsecond{31.85} & \dirsecond{0.982}
    & 38.67 & \dirsecond{0.984}
    & 31.46 & \dirsecond{0.892} & 28.50 & 0.866 & 23.03 & 0.857
    & 30.70 & 0.916 \\
MIRAGE~\cite{MIRAGE} & ICLR'26
    & 31.45 & 0.980 & \dirsecond{38.92} & \dirbest{0.985}
    & 31.41 & \dirsecond{0.892} & 28.10 & 0.858
    & \dirsecond{23.59} & \dirsecond{0.858} & 30.68 & 0.914 \\
BaryIR~\cite{BaryIR} & TPAMI'26
    & 31.20 & 0.979 & 38.10 & 0.982
    & 31.43 & 0.891 & 29.51 & 0.889 & 23.37 & 0.854
    & \dirsecond{30.72} & \dirsecond{0.919} \\
\midrule
\textbf{DirMamba} & -
    & \dirbest{33.63} & \dirbest{0.985}
    & \dirbest{39.01} & \dirbest{0.985}
    & \dirbest{31.52} & \dirbest{0.894}
    & \dirbest{30.24} & \dirbest{0.901}
    & \dirbest{23.98} & \dirbest{0.861}
    & \dirbest{31.68} & \dirbest{0.925} \\
\bottomrule
\end{tabularx}
\vspace{-12pt}
\end{table*}

\begin{table*}[t]
\centering
\caption{Quantitative comparison on CDD-11. Each cell reports PSNR (dB) / SSIM on full RGB images. The best and second-best values for each metric are
highlighted with
{\setlength{\fboxsep}{1pt}%
  \colorbox{DirMambaBest}{Red} and
  \colorbox{DirMambaSecond}{Blue}} backgrounds, respectively.}
\label{tab:cdd11}
\footnotesize
\setlength{\tabcolsep}{1.5pt}
\renewcommand{\arraystretch}{1}
\setlength{\aboverulesep}{1pt}
\setlength{\belowrulesep}{1pt}
\setlength{\fboxsep}{0pt}

\resizebox{\textwidth}{!}{%
\begin{tabular}{@{\hspace{4pt}}l*{12}{c}@{\hspace{4pt}}}
\toprule
\multirow{2}{*}{\textbf{Method}}
    & \multicolumn{4}{c}{\textbf{Single}}
    & \multicolumn{5}{c}{\textbf{Double}}
    & \multicolumn{2}{c}{\textbf{Triple}}
    & \multirow{2}{*}{\textbf{Average}} \\
\cmidrule(lr){2-5}\cmidrule(lr){6-10}\cmidrule(lr){11-12}
    & \textbf{Low (L)} & \textbf{Haze (H)}
    & \textbf{Rain (R)} & \textbf{Snow (S)}
    & \textbf{L+H} & \textbf{L+R} & \textbf{L+S}
    & \textbf{H+R} & \textbf{H+S}
    & \textbf{L+H+R} & \textbf{L+H+S} & \\
\midrule
AirNet~\cite{airnet}
    & 24.83/0.778 & 24.21/0.951 & 26.55/0.891 & 26.79/0.919
    & 23.23/0.779 & 22.82/0.710 & 23.29/0.723 & 22.21/0.868 & 23.29/0.901
    & 21.80/0.708 & 22.24/0.725 & 23.75/0.814 \\
PromptIR~\cite{promptIR}
    & 26.32/0.805 & 26.10/0.969 & 31.56/0.946 & 31.53/0.960
    & 24.49/0.789 & 25.05/0.771 & 24.51/0.761 & 24.54/0.924 & 23.70/0.925
    & 23.74/0.752 & 23.33/0.747 & 25.90/0.850 \\
WeatherDiff~\cite{weatherdiff}
    & 23.58/0.763 & 21.99/0.904 & 24.85/0.885 & 24.80/0.888
    & 21.83/0.756 & 22.69/0.730 & 22.12/0.707 & 21.25/0.868 & 21.99/0.868
    & 21.23/0.716 & 21.04/0.698 & 22.49/0.799 \\
WGWS-Net~\cite{WGWS}
    & 24.39/0.774 & 27.90/0.982 & 33.15/0.964 & 34.43/0.973
    & 24.27/0.800 & 25.06/0.772 & 24.60/0.765 & 27.23/0.955 & 27.65/0.960
    & 23.90/0.772 & 23.97/0.771 & 26.96/0.863 \\
OneRestore~\cite{onerestore}
    & 26.48/0.826 & 32.52/0.990 & 33.40/0.964 & 34.31/0.973
    & 25.79/0.822 & 25.58/0.799 & 25.19/0.789 & 29.99/0.957 & 30.21/0.964
    & 24.78/0.788 & 24.90/0.791 & 28.47/0.878 \\
MoCE-IR~\cite{moceir}
    & 27.26/0.824 & 32.66/0.990 & 34.31/0.970 & 35.91/0.980
    & 26.24/0.817 & 26.25/0.800 & 26.04/0.793 & 29.93/0.964 & 30.19/0.970
    & 25.41/0.789 & 25.39/0.790 & 29.05/0.881 \\
VIVNet~\cite{vivnet}
    & \dirsecond{27.67/0.837}
    & \colorbox{DirMambaSecond}{\strut 37.42}/\colorbox{DirMambaBest}{\strut 0.995}
    & \dirsecond{35.07/0.972}
    & \colorbox{DirMambaSecond}{\strut 36.79}/0.978
    & \dirsecond{27.20/0.834} & \dirsecond{26.82/0.816}
    & \dirsecond{26.75/0.810} & \dirsecond{32.86/0.971} & \dirsecond{33.42/0.976}
    & \dirsecond{26.37/0.808} & \dirsecond{26.41/0.809} & \dirsecond{30.62/0.891} \\
MIRAGE~\cite{MIRAGE}
    & 27.41/0.833 & 33.12/\colorbox{DirMambaSecond}{\strut 0.992}
    & 34.66/0.971 & 35.98/\colorbox{DirMambaSecond}{\strut 0.981}
    & 26.55/0.828 & 26.53/0.810 & 26.33/0.803 & 30.32/0.965 & 30.27/0.969
    & 25.59/0.801 & 25.86/0.799 & 29.33/0.887 \\
\midrule
\textbf{DirMamba}
    & \dirbest{27.97/0.843} & \dirbest{40.58/0.995}
    & \dirbest{36.17/0.978} & \dirbest{38.32/0.984}
    & \dirbest{27.59/0.841} & \dirbest{27.28/0.826} & \dirbest{27.14/0.819}
    & \dirbest{34.22/0.976} & \dirbest{35.19/0.980}
    & \dirbest{26.71/0.819} & \dirbest{26.97/0.819} & \dirbest{31.65/0.898} \\
\bottomrule
\end{tabular}%
}
\vspace{-6pt}
\end{table*}

\section{Experiments}
\subsection{Experimental Settings}
\textbf{Datasets.} Following prior work~\cite{moceir,vivnet}, we use the same benchmark datasets and evaluate DirMamba under two settings: (i) AiO restoration and (ii) Composite degradations restoration. In the AiO setting, we use the SOTS subsets from the RESIDE~\cite{sots} for dehazing and the Rain100L~\cite{rain100l} for deraining. For denoising, we add Gaussian noise at three levels $(\sigma\in\{15,25,50\})$ to clean images of BSD400~\cite{bsd400} and WED~\cite{wed} for training and to images from BSD68~\cite{bsd68} for testing. For deblurring and low-light enhancement, we employ the GoPro~\cite{gopro} and the LOL~\cite{lol}, respectively. In the composite degradations setting, we conduct the experiment on the CDD-11~\cite{onerestore}, which covers four individual degradations, five pairwise combinations, and two three-way combinations.

\textbf{Implementation Details.}
Our DirMamba adopts a three-level encoder--decoder with channel widths of $[48,96,192]$. From finest to coarsest, there are $[6,6,12]$ DirBlocks at each encoder--decoder level. For all three levels, the image patch size used in DirMamba module is set as $8\times8$. For the IGT affinity score, we set $\lambda_s=1$, $\lambda_a=1$, $\lambda_c=0.5$, and $\lambda_e=0.25$. For the training objective, we set $\lambda_{\mathrm{fft}}=0.1$, $\lambda_{\mathrm{aux}}=0.05$, and $\lambda_{\mathrm{unc}}=0.01$. We train our DirMamba for 150 epochs on $128\times128$ crops with a batch size of 32. We use AdamW optimizer $(\beta_1,\beta_2)=(0.9,0.999)$ with an initial learning rate of $2\times10^{-4}$, and a cosine annealing schedule. To enhance generalization, we adopt the data augmentation techniques such as horizontal and vertical flipping. For composite degradations, we adopt the same optimization settings as in prior work~\cite{vivnet}. All experiments are conducted on eight NVIDIA GeForce RTX 4090 GPUs.

\begin{figure*}[!t]
    \vspace{-2pt}
    \centering
    \includegraphics[width=0.99\textwidth
    ]{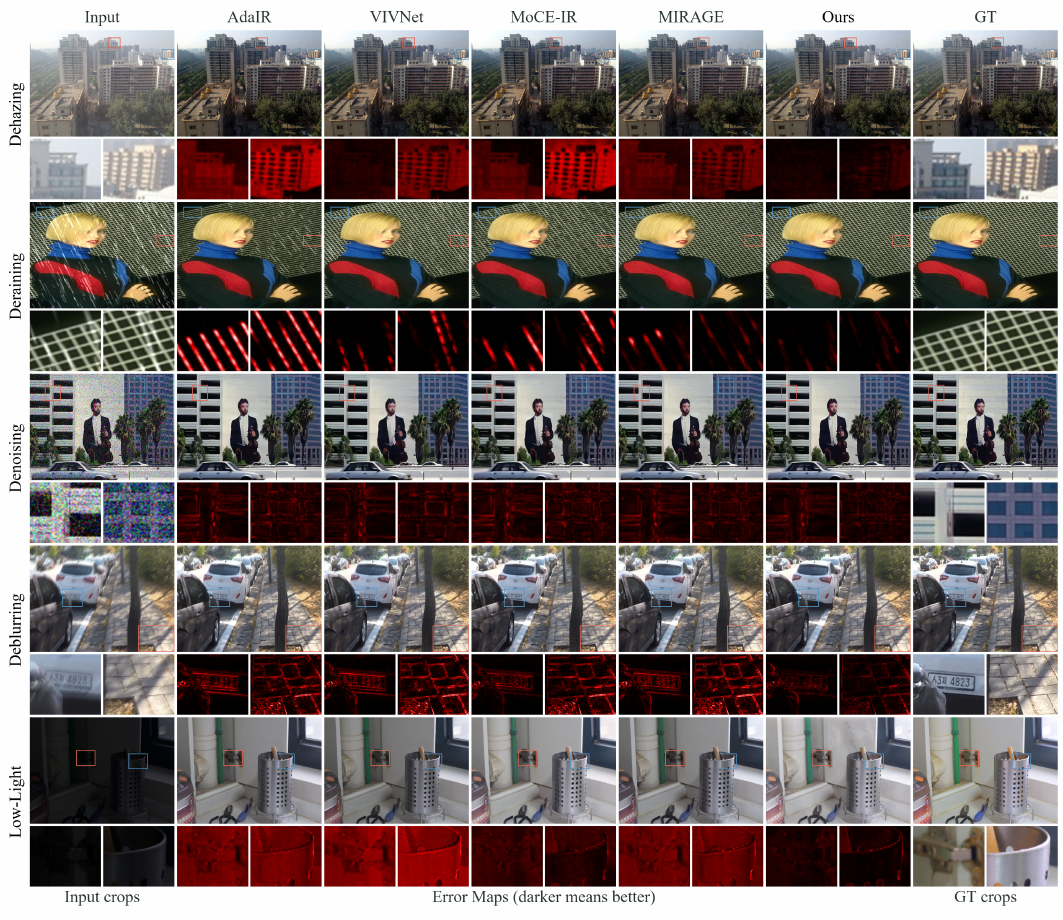}
    \caption{Qualitative comparisons across five degradation types in the five-task AiO setting. DirMamba restores local texture details such as the mesh pattern and recovers continuous global contours such as the building roofline. The error maps for the boxed regions show pixel-wise errors relative to the ground truth, with darker pixels indicating smaller errors.}
    \label{fig:visualresults}
    \vspace{-24pt}
\end{figure*}

\subsection{Comparison to State-of-the-Art Methods}
\textbf{Comparison on Three Degradation Tasks.} 
We first evaluate DirMamba in the three-task AiO setting, where a single model restores images degraded by haze, rain streaks, or Gaussian noise. As shown in \Cref{tab:three-task}, DirMamba achieves the highest average PSNR of 33.31\,dB and the highest average SSIM of 0.922. Its average PSNR is higher than the second-best score by 0.40\,dB, with VIVNet~\cite{vivnet} and MIRAGE~\cite{MIRAGE} both scoring 32.91\,dB. For dehazing on SOTS, DirMamba achieves its largest PSNR gain across the three tasks, surpassing the second-best method VIVNet~\cite{vivnet} by 1.54\,dB. For denoising on BSD68, DirMamba achieves the best PSNR and SSIM at all three noise levels, showing that it generalizes to test images with different noise severities. At a noise level of 50, it matches Perceive-IR~\cite{perceiveir} in PSNR and improves SSIM by 0.004, indicating closer structural agreement with the ground truth under stronger noise.

\textbf{Comparison on Five Degradation Tasks.}
We further evaluate our method in the five-task AiO setting, which adds motion deblurring and low-light enhancement to the three-task setting. As shown in \Cref{tab:five-task}, DirMamba achieves the best quantitative results on all five tasks, with the highest average PSNR of 31.68\,dB and the highest average SSIM of 0.925. Compared with the second-best method BaryIR~\cite{BaryIR}, DirMamba improves average PSNR by 0.96\,dB. For dehazing on SOTS, DirMamba achieves its largest PSNR gain across the five tasks, surpassing the second-best method VIVNet~\cite{vivnet} by 1.78\,dB. For motion deblurring on GoPro, DirMamba achieves an SSIM comparable to MoCE-IR~\cite{moceir} and improves PSNR by 0.19\,dB. For low-light enhancement on LOL, it gains 0.39\,dB over MIRAGE~\cite{MIRAGE}.

\textbf{Comparison on Composite Degradations.}
We further evaluate DirMamba on CDD-11~\cite{onerestore} using a single model for all 11 degradation conditions. These include four single degradations, namely low light (L), haze (H), rain (R), and snow (S), as well as five double-degradation conditions (e.g., L+H and H+R) and two triple-degradation conditions (e.g., L+H+R). As shown in \Cref{tab:cdd11}, DirMamba achieves the best performance in all 11 conditions, with the highest average PSNR of 31.65\,dB and the highest average SSIM of 0.898. Compared with the second-best method VIVNet~\cite{vivnet}, DirMamba improves average PSNR by 1.03\,dB and average SSIM by 0.007. For single degradations, the PSNR gain averages 1.52\,dB and reaches 3.16\,dB on haze. The gains extend to all composite conditions, averaging 0.87\,dB for double degradations and 0.45\,dB for triple degradations. The largest gains in these two groups are 1.77\,dB on H+S and 0.56\,dB on L+H+S, respectively.

\textbf{Visual Results.}
\Cref{fig:visualresults} presents qualitative comparisons in the five-task AiO setting. We further provide error maps, with darker pixels indicating smaller errors. DirMamba shows smaller residuals in the boxed regions. For dehazing, the error map of our method shows smaller residuals along the stepped roofline against the sky and around the rows of windows. In the deraining example, DirMamba removes the rain streaks that cross the background lattice and preserves both sets of diagonal lines in the underlying pattern. For image denoising, DirMamba preserves the parallel bands on the building facade and the rectangular window grid. For image deblurring, DirMamba makes the license-plate characters more legible, recovers a sharper plate outline, and yields smaller residuals along the joints between the paving stones. For low-light enhancement, DirMamba's restored image reveals the wall fitting beside the green pipe, and the error map shows smaller residuals along the cylinder's curved rim, indicating a closer match to the ground-truth contour. DirMamba preserves the directionality of local textures and recovers global background contours that more closely match the ground truth.

\begin{table}[!t]
    \vspace{-8pt}
    \centering
    \caption{Ablation of DirMamba in the three-task AiO setting.}
    \label{tab:component-ablation}
    \footnotesize
    \setlength{\tabcolsep}{2pt}
    \setlength{\aboverulesep}{1pt}
    \setlength{\belowrulesep}{1pt}
    \begin{tabularx}{\columnwidth}{%
        @{\hspace{4pt}}
        *{4}{>{\centering\arraybackslash}X}|
        *{2}{>{\centering\arraybackslash}X}
        @{\hspace{4pt}}}
    \toprule
    \multirow{2}{*}{Setting}
        & \multirow{2}{*}{IDS}
        & \multirow{2}{*}{IGT}
        & \multicolumn{1}{c|}{\multirow{2}{*}{UFFN}}
        & \multicolumn{2}{c@{\hspace{4pt}}}{\textbf{Average}} \\
        & & & & PSNR & SSIM \\
    \midrule
    (a) &              &              &              & 32.95 & 0.921 \\
    (b) & $\checkmark$ &              &              & 33.08 & 0.921 \\
    (c) &              & $\checkmark$ &              & 33.07 & 0.921 \\
    (d) & $\checkmark$ & $\checkmark$ &              & 33.19 & 0.922 \\
    (e) &              &              & $\checkmark$ & 33.04 & 0.921 \\
    \rowcolor{black!7}
    (f) & $\checkmark$ & $\checkmark$ & $\checkmark$ & 33.31 & 0.922 \\
    \bottomrule
    \end{tabularx}
    \vspace{-5pt}
\end{table}

\subsection{Ablation Studies}
\textbf{Effect of Each Component.} We evaluate the contribution of each component in the three-task AiO setting. As shown in \Cref{tab:component-ablation}, all three proposed components improve restoration performance when added individually to the baseline. The introduction of IDS yields a PSNR gain of 0.13\,dB, indicating that intra-patch scanning benefits from following local texture directions. Replacing IDS with IGT, which guides traversal across patches to recover global background contours, yields a gain of 0.12\,dB over the baseline. The joint use of IDS and IGT raises PSNR to 33.19\,dB, suggesting that the two forms of structural guidance complement each other. We further incorporate UFFN to refine structural features under uncertainty supervision, achieving the best performance of 33.31\,dB. To isolate the effect of UFFN, we also add it directly to the baseline and observe a PSNR gain of 0.09\,dB.

\textbf{Efficiency Analysis.} \Cref{tab:efficiency} compares efficiency and restoration quality in the three-task AiO setting. DirMamba has a parameter count close to that of MoCE-IR~\cite{moceir} and a FLOP count comparable to that of BaryIR~\cite{BaryIR}. It uses less peak GPU memory than PromptIR~\cite{promptIR}, AdaIR~\cite{adair}, and BaryIR~\cite{BaryIR} and achieves the highest average PSNR of 33.31\,dB. DirMamba thus achieves higher restoration quality with resource requirements comparable to those of representative all-in-one methods.

\begin{table}[t]
    \centering
    \vspace{-8pt}
    \caption{Efficiency analysis in the three-task AiO setting. FLOPs and peak GPU memory are measured on $256 \times 256$ inputs.}
    \label{tab:efficiency}
    \footnotesize
    \setlength{\tabcolsep}{3pt}
    \begin{tabular*}{\columnwidth}{@{\extracolsep{\fill}}lcccc@{}}
        \toprule
        Method & Params. (M) & FLOPs (G) & Peak Mem. (M) & PSNR (dB) \\
        \midrule
        PromptIR~\cite{promptIR}         & 35.6         & 175.6         & 720.3          & 32.06          \\
        AirNet~\cite{airnet}            & 8.9          & 449.4         & 361.8          & 31.20          \\
        AdaIR~\cite{adair}             & 28.8         & 164.5         & 685.9          & 32.69          \\
        MoCE-IR~\cite{moceir}           & 25.4         & 96.1          & \textbf{323.0} & 32.73          \\
        VIVNet~\cite{vivnet}            & \textbf{7.4} & \textbf{80.8}          & 371.3          & 32.91          \\
        BaryIR~\cite{BaryIR}            & 53.8         & 216.1         & 817.8          & 32.86          \\
        \midrule
        \textbf{DirMamba} & 24.6         & 221.8         & 437.0          & \textbf{33.31} \\
        \bottomrule
    \end{tabular*}
    \vspace{-5pt}
\end{table}

\begin{figure}[t]
    \centering
    \includegraphics[
        width=\linewidth
    ]{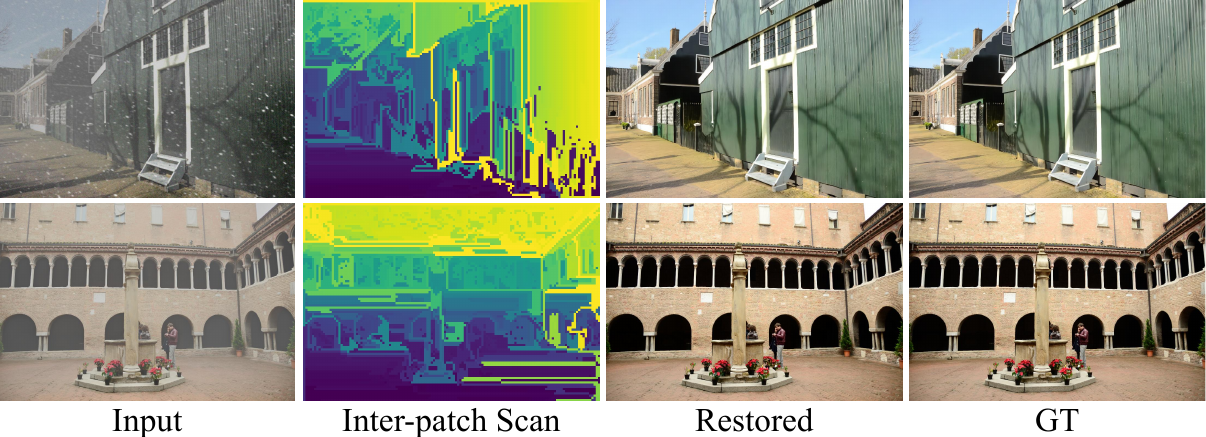}
    \caption{Visualization of the inter-patch traversal produced by IGT. The heatmaps encode patch visitation order from light to dark, with each color marking a scan segment.}
    \label{fig:igt}
    \vspace{-18pt}
\end{figure}

\textbf{Visualization of IGT.}
IGT orders patches by structural affinity score to guide Mamba's cross-patch context propagation for global background contour recovery. As shown in \Cref{fig:igt}, the top row illustrates how transitions between scan segments follow the receding roofline and how narrow vertical segments align with the sides of the large doorway. In the bottom example, long horizontal segments follow the ledges above and below the upper arcade, and segment boundaries trace parts of the ground-floor arches. These examples show that IGT guides the inter-patch scan along global background contours.

\begin{figure}[t]
    \centering
    \includegraphics[
        width=\linewidth
    ]{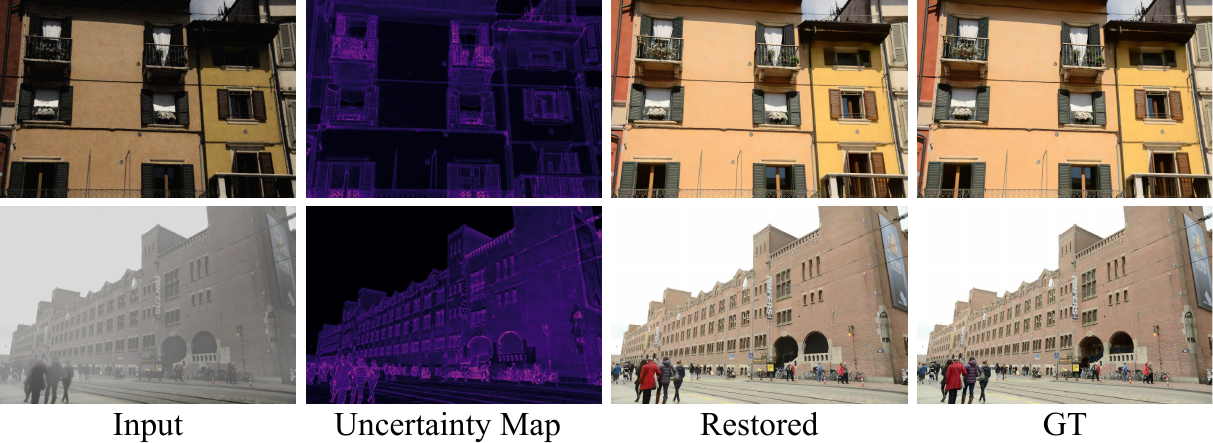}
    \caption{Visualization of the uncertainty maps associated with the intermediate reconstructions produced by the final block. Brighter regions indicate higher estimated uncertainty.}
    \label{fig:uncer_map}
    \vspace{-24pt}
\end{figure}

\textbf{Visualization of Uncertainty Maps.}
To support reliable structural feature refinement, UFFN regularizes feature learning through a gating mechanism supervised by spatially varying uncertainty in intermediate reconstructions. As shown in \Cref{fig:uncer_map}, the top example exhibits higher uncertainty along the shutter slats and lower values on flat walls. In the bottom example, brighter responses trace the building's roofline against the sky. These maps suggest that $\mathcal{L}_{\text{unc\_aux}}$ and $\mathcal{L}_{\text{unc\_var}}$ guide the gate to account for higher reconstruction uncertainty around local textures and global contours, with lower uncertainty in smooth regions.

\section{Conclusion}
In this work, we present DirMamba, a directional Mamba framework that integrates structural guidance with uncertainty supervision for AiO image restoration. To align the scan order with local texture directions, we use local structure tensors to dynamically and explicitly select an intra-patch scan mode. To recover global background contours across regions, we adaptively determine the inter-patch traversal using a greedy algorithm guided by structural affinity scores. To support reliable structural feature refinement, we introduce an uncertainty-supervised gating mechanism in the feed-forward network. Our proposed DirMamba achieves state-of-the-art performance on multiple AiO image restoration benchmarks.
\section*{LLM Usage Statement}
We prepared the framework illustration by manually revising an initial draft generated with ChatGPT (OpenAI). Elsewhere in the manuscript, ChatGPT assisted with polishing selected passages and adjusting the layout of several figures and tables. We also used it to revise portions of the implementation code. The authors reviewed all AI-assisted material and take full responsibility for the submission.
{
    \small
    \bibliographystyle{ieeenat_fullname}
    \bibliography{main}
}

\appendix
\clearpage
\maketitlesupplementary

\noindent\textbf{Supplementary Material Overview}

\textbf{\Cref{sec:greedy_alg}} details the greedy algorithm for inter-patch global traversal (IGT) described in \Cref{sec:dirmamba_module}.

\textbf{\Cref{sec:addition_vis}} illustrates the scan directions selected by Intra-Patch Direction Scanning (IDS)  and presents additional qualitative comparisons in the three-task and five-task all-in-one (AiO) restoration settings, as well as in the composite degradations setting on CDD-11.

\textbf{\Cref{sec:single_task}} reports additional single-task image restoration results for dehazing, desnowing, deraining, and low-light enhancement.

\renewcommand{\algorithmicrequire}{\textbf{Input:}}
\renewcommand{\algorithmicensure}{\textbf{Output:}}

\section{Greedy Inter-Patch Global Traversal}
\label{sec:greedy_alg}
\vspace{-10pt}
\begin{algorithm}[H]
\caption{Greedy Inter-Patch Global Traversal}
\label{alg:supp-igt-greedy}
\begin{algorithmic}[1]
\Require Patch count $N$, neighbor index lists $\mathcal{N}$, affinity scores $s^{(i)}_{\mathcal{P}\to\mathcal{Q}}$, and patch indices $\mathcal{S}$ flattened in serpentine order
\Ensure Visit order $\mathrm{seq}$ and its inverse $\mathrm{seq}^{-1}$

\State $V[0],\ldots,V[N-1]\gets\mathrm{False}$
\State $m\gets 0$ \Comment{Index of current patch $\mathcal{P}$}
\State $j\gets 0$ \Comment{Fallback cursor in $\mathcal{S}$}

\For{$k=0,\ldots,N-1$}
    \State $\mathrm{seq}[k]\gets m$,
           $\mathrm{seq}^{-1}[m]\gets k$,
           $V[m]\gets\mathrm{True}$
    \If{$k=N-1$}
        \State \textbf{break}
    \EndIf

    \State $n^\star\gets\emptyset$ \Comment{Best unvisited neighbor index}
    \State $s_{\mathrm{best}}\gets-\infty$ \Comment{Initialize the best score}
    \For{$n$ in $\mathcal{N}(m)$}    \Comment{Index of neighbor $\mathcal{Q}$}
        \If{$V[n]=\mathrm{False}$ and
            $s^{(i)}_{\mathcal{P}\to\mathcal{Q}}>s_{\mathrm{best}}$}
            \State $n^\star\gets n$
            \State $s_{\mathrm{best}}\gets s^{(i)}_{\mathcal{P}\to\mathcal{Q}}$
        \EndIf
    \EndFor

    \If{$n^\star=\emptyset$}
        \While{$V[\mathcal{S}[j]]=\mathrm{True}$}
            \State $j\gets j+1$
        \EndWhile
        \State $m\gets\mathcal{S}[j]$
    \Else
        \State $m\gets n^\star$
    \EndIf
\EndFor

\State \Return $\mathrm{seq},\mathrm{seq}^{-1}$
\end{algorithmic}
\end{algorithm}
\vspace{-4pt}
Algorithm~\ref{alg:supp-igt-greedy} details the greedy traversal for inter-patch global traversal (IGT) described in \Cref{sec:dirmamba_module}. At scale $i$, we number the $N$ patches from $0$, proceeding left to right within each row and top to bottom across rows. We use $m$ for the index of the current patch $\mathcal{P}$ and $n$ for that of a neighboring patch $\mathcal{Q}$. The list $\mathcal{N}(m)$ contains the indices of the eight-connected neighbors of $\mathcal{P}$ in increasing order. To define all eight neighbor positions for boundary patches, we treat the patch-index grid as padded with $-1$ on all four sides and skip the padded entries to avoid out-of-bounds access. We compare candidates using the structural affinity score $s^{(i)}_{\mathcal{P}\to\mathcal{Q}}$ from Eq.~\eqref{eq:structural_affinity} and choose the smallest index among candidates with the highest score. If the search yields no candidate, we fall back to $\mathcal{S}$. We form $\mathcal{S}$ by flattening the original patch-index grid in serpentine order, reading the top row from left to right and reversing direction on each subsequent row.

At step $k$, we store the current patch index $m$ in $\mathrm{seq}[k]$ and its visit step in $\mathrm{seq}^{-1}[m]$, then mark the patch as visited in $V[m]$. During the neighbor search, $n^\star$ holds the best unvisited neighbor index found so far and $s_{\mathrm{best}}$ holds its score. If $n^\star$ remains $\emptyset$, we resume the search at position $j$ in $\mathcal{S}$ and take the first unvisited patch. All entries before $j$ have already been visited. Each step checks at most eight neighbors, and the fallback cursor advances at most $N$ times in total, giving an $O(N)$ traversal. By favoring transitions with high structural affinity, IGT helps the selective scan carry context across patch boundaries and recover global background contours.

\begin{figure}[!t]
    \centering
    \includegraphics[width=\linewidth]{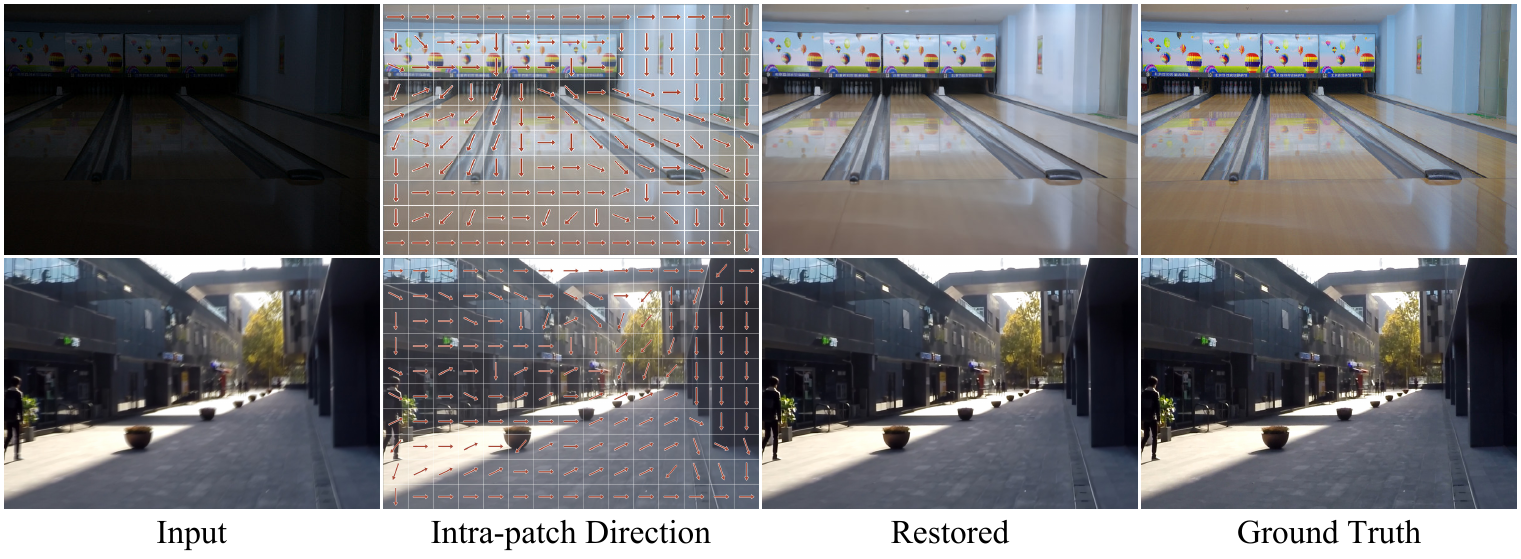}
    \caption{Visualization of intra-patch scan directions for low-light enhancement (top) and motion deblurring (bottom). Each arrow indicates the scan orientation for one patch. For readability, we compute and display the directions using larger patches.}
    \label{fig:ids}
    \vspace{-24pt}
\end{figure}

\begin{table}[!t]
\centering
\caption{Single-task dehazing results on Haze4K~\cite{haze4k}.
{\setlength{\fboxsep}{1pt}%
 \colorbox{DirMambaBest}{Red} and
 \colorbox{DirMambaSecond}{blue}} backgrounds indicate the best and
second-best values for each metric, respectively.}
\label{tab:haze4k}

\normalsize
\setlength{\tabcolsep}{4pt}
\renewcommand{\arraystretch}{1.15}
\begin{tabularx}{\columnwidth}{
    l
    >{\raggedright\arraybackslash}X
    cc
}
\toprule
\textbf{Method} & \textbf{Venue} & \textbf{PSNR} $\uparrow$ & \textbf{SSIM} $\uparrow$ \\
\midrule
MSBDN~\cite{MSBDN} & CVPR'20       & 22.99             & 0.85             \\
FFA-Net~\cite{FFANet} & AAAI'20    & 26.96             & 0.95             \\
PMNet~\cite{pmnet} & ECCV'22     & 33.49             & \dirsecond{0.98} \\
FSNet~\cite{fsnet} & PAMI'24     & 34.12             & \dirbest{0.99}   \\
DEA-Net-CR~\cite{deanet} & TIP'24   & 34.25             & \dirbest{0.99}   \\
ConvIR-L~\cite{convir} & PAMI'24    & 34.50             & \dirbest{0.99}   \\
MT-L V2~\cite{MTLV2} & PAMI'25      & 34.92             & \dirbest{0.99}   \\
WDMamba~\cite{WDMamba} & TCSVT'26  & 35.88             & \dirbest{0.99}   \\
AdaptIR-L~\cite{adaptIR} & TIP'26  & 35.82             & \dirbest{0.99}   \\
VIVNet-L~\cite{vivnet} & PAMI'26    & \dirsecond{36.43} & \dirbest{0.99}   \\
\midrule
\textbf{DirMamba} & -       & \dirbest{38.63}   & \dirbest{0.99}   \\
\bottomrule
\end{tabularx}
\end{table}

\section{Additional Visual Results}
\label{sec:addition_vis}
\subsection{Visualization of IDS}
IDS selects a scan mode for each patch based on its estimated texture directions. In the top example of \Cref{fig:ids}, the arrows follow the slanted bowling-lane dividers and turn vertical along the wall panels on the right. In the bottom example, the arrows run horizontally along the bands of the left facade and vertically along the columns on the right. By adapting the scan to these local directions, IDS keeps features along an edge or texture line close together in the sequence, helping Mamba preserve detail during restoration.

\subsection{Qualitative Comparisons across Restoration Settings}
\begin{figure*}[p]
    \centering
    \includegraphics[width=\textwidth
    ]{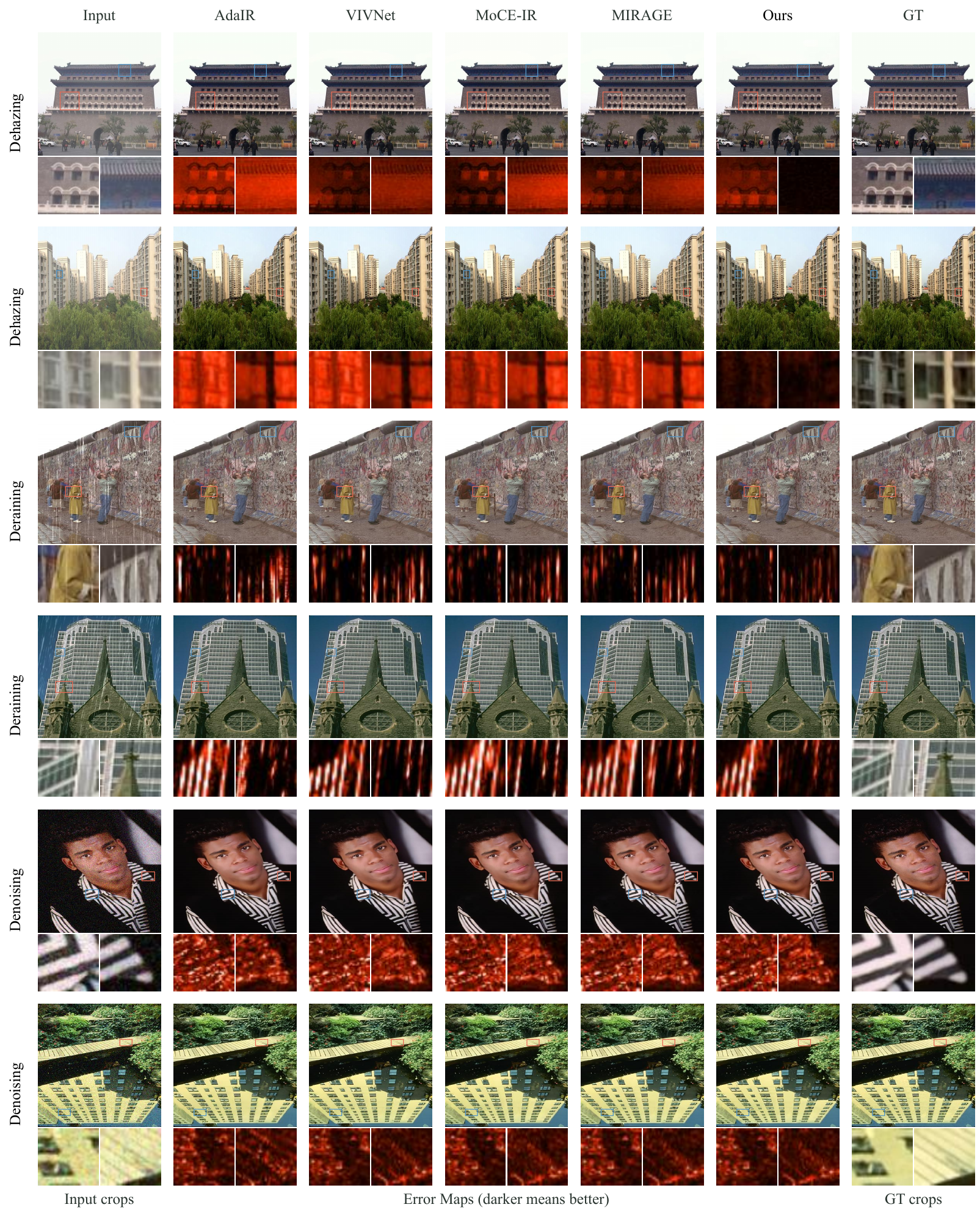}
    \caption{Qualitative comparisons in the three-task AiO setting. The error maps for the boxed regions show pixel-wise errors relative to the ground truth, with darker pixels indicating smaller errors.}
    \label{fig:suppl_3task}
\end{figure*}

\begin{figure*}[p]
    \centering
    \makebox[\textwidth][c]{%
        \includegraphics[width=1.03\textwidth]{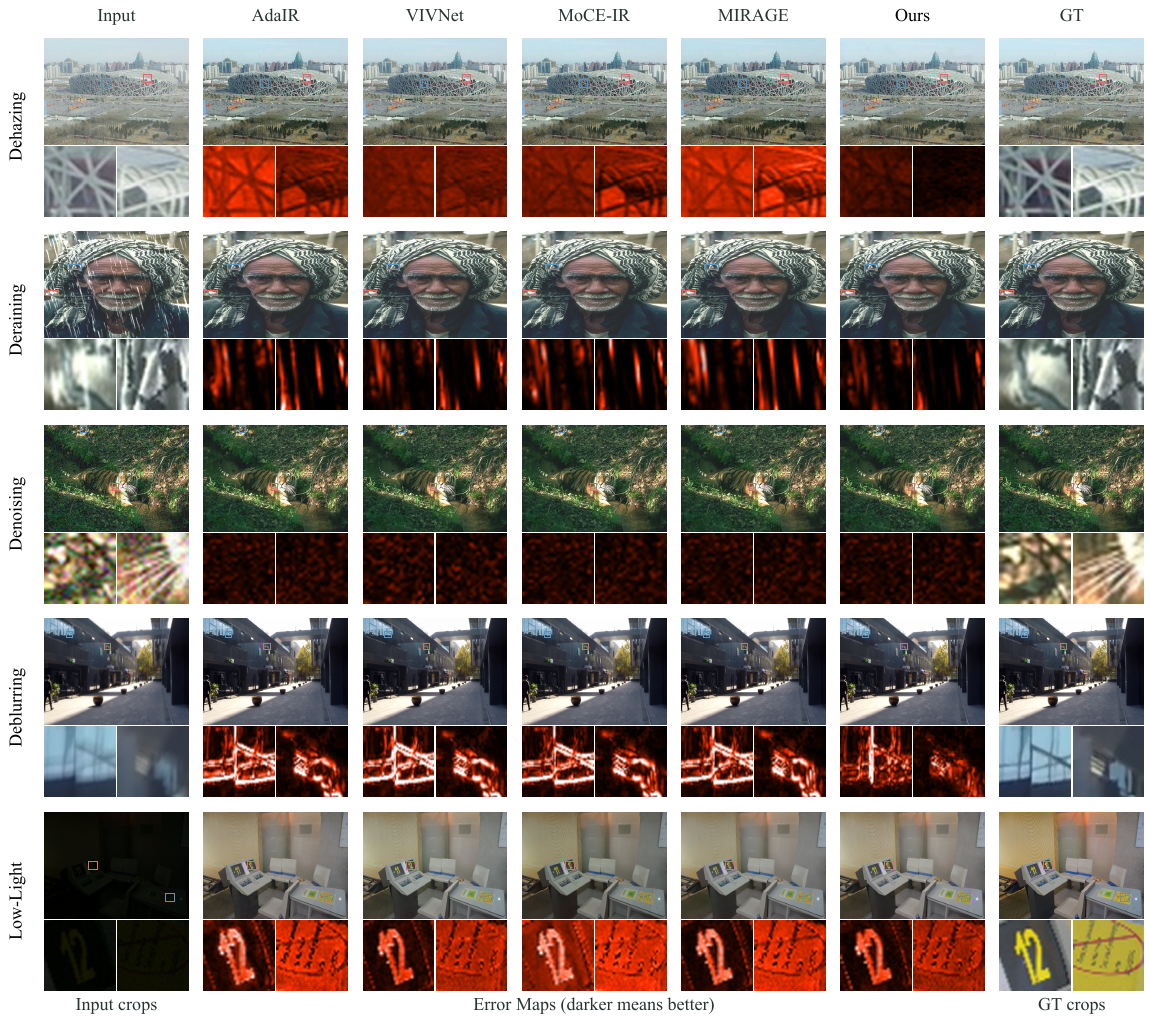}%
    }
    \caption{Qualitative comparisons in the five-task AiO setting (Part~1). The error maps for the boxed regions show pixel-wise errors relative to the ground truth, with darker pixels indicating smaller errors.}
    \label{fig:suppl_5task1}
\end{figure*}

\begin{figure*}[p]
    \centering
    \makebox[\textwidth][c]{%
        \includegraphics[width=1.03\textwidth]{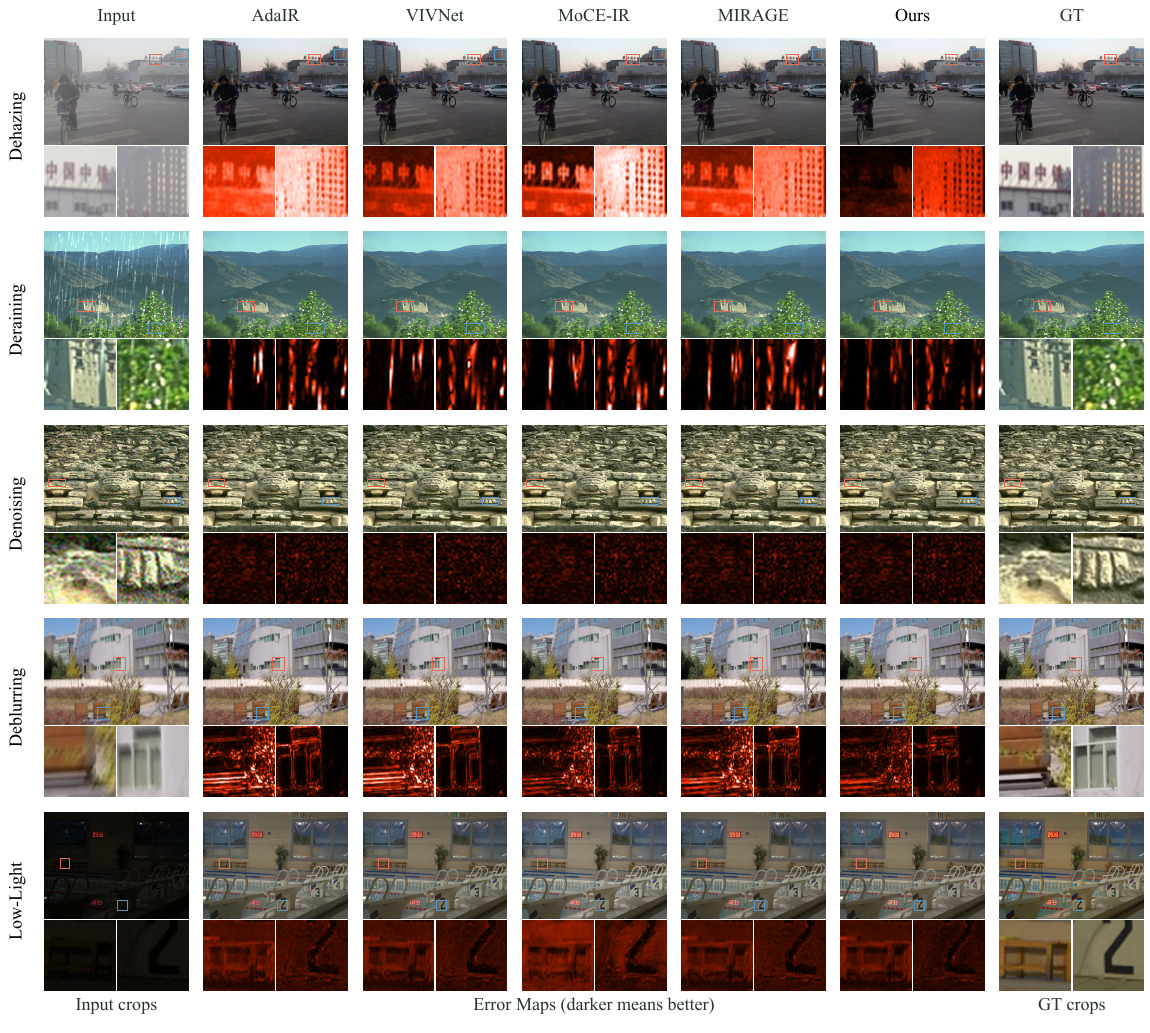}%
    }
    \caption{Qualitative comparisons in the five-task AiO setting (Part~2). The error maps for the boxed regions show pixel-wise errors relative to the ground truth, with darker pixels indicating smaller errors.}
    \label{fig:suppl_5task2}
\end{figure*}

We provide additional qualitative comparisons in the three-task and five-task AiO settings and on CDD-11, with boxed regions highlighting fine textures and background contours. In the three-task examples in \Cref{fig:suppl_3task}, the error map shows smaller residuals along the tiled eaves after dehazing and rain streaks on the graffiti-covered wall after deraining. Denoising reduces grain while retaining the parallel stripes on the shirt collar. \Cref{fig:suppl_5task1} and \Cref{fig:suppl_5task2} show our qualitative results for the five-task AiO setting. In \Cref{fig:suppl_5task1}, DirMamba shows smaller residuals around the stadium's curved roof supports after dehazing and suppresses rain streaks over the patterned headscarf. In \Cref{fig:suppl_5task2}, the grooves in the carved stone remain visible after denoising, and the wooden bench slats become clearer after deblurring. Low-light enhancement makes the number 2 on the pool starting block legible.

\begin{figure*}[p]
    \vspace{-12pt}
    \centering
   \scalebox{1.15}[1]{%
        \includegraphics[width=0.84\textwidth]{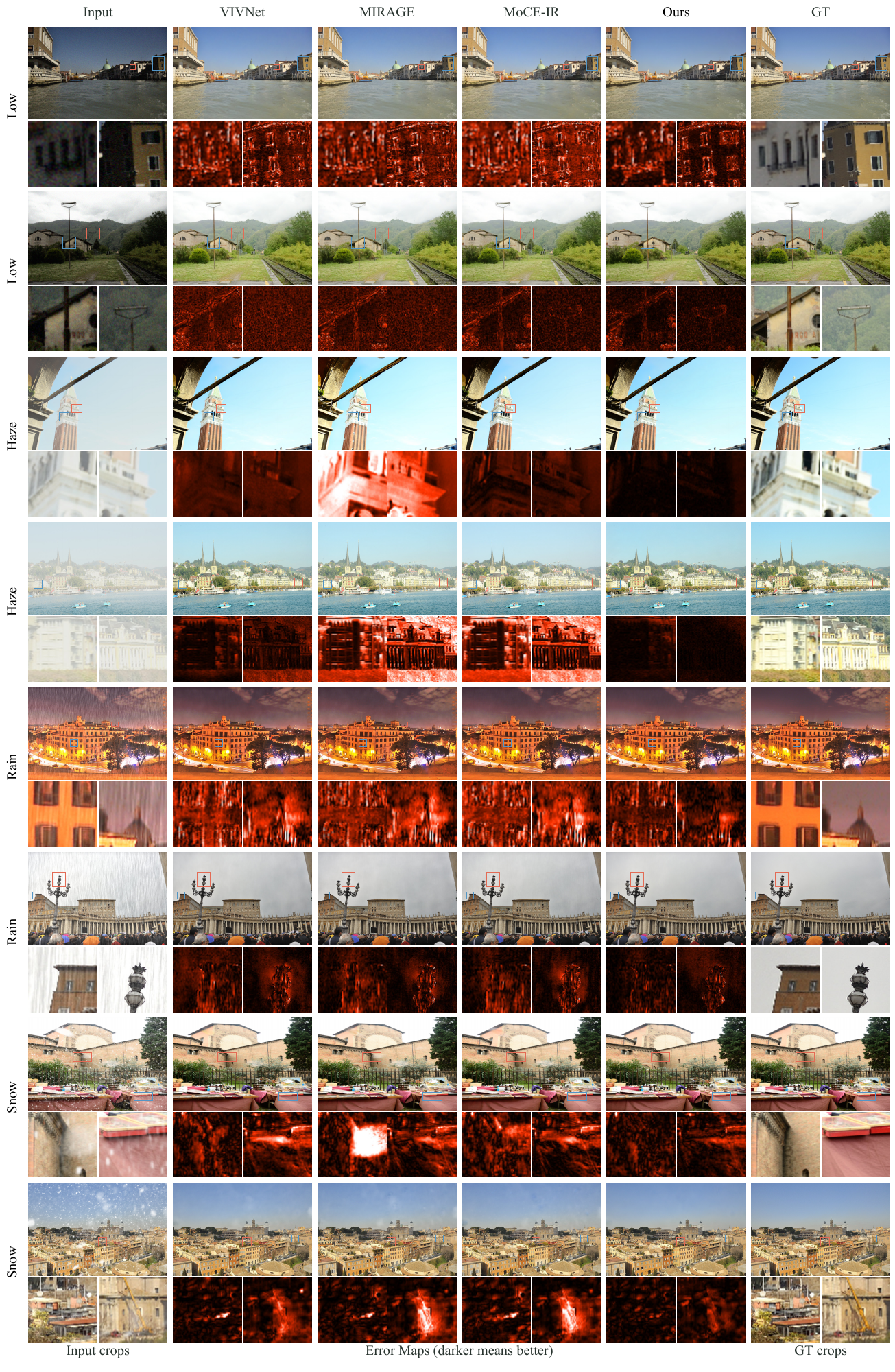}%
    }
    \caption{Qualitative comparisons on CDD-11 under single-degradation conditions. The error maps for the boxed regions show pixel-wise errors relative to the ground truth, with darker pixels indicating smaller errors.}
    \label{fig:cdd_suppl_single}
\end{figure*}

\begin{figure*}[p]
    \vspace{-12pt}
    \centering
    \includegraphics[width=0.97\textwidth
    ]{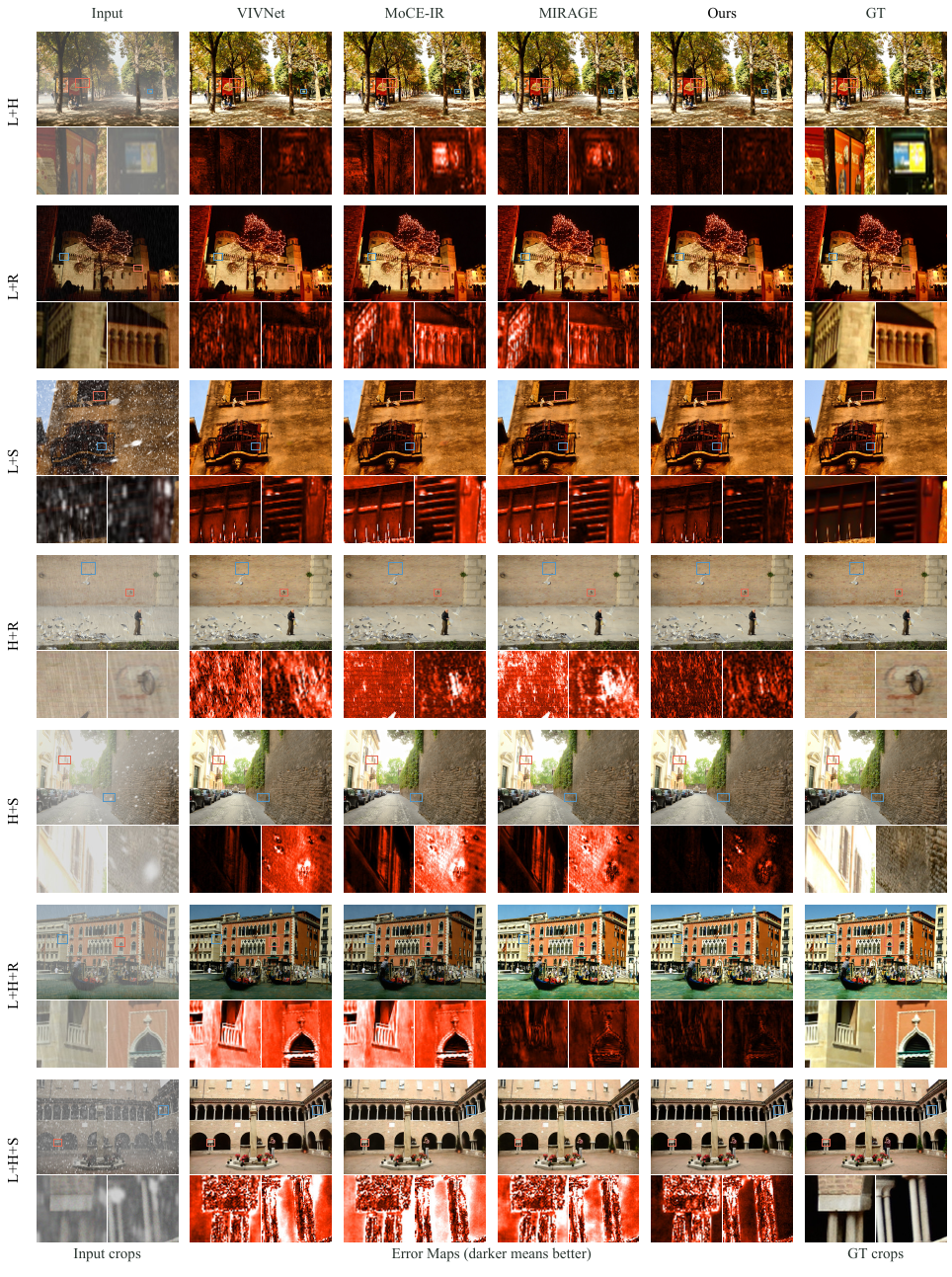}
    \caption{Qualitative comparisons on CDD-11 under composite-degradation conditions. The error maps for the boxed regions show pixel-wise errors relative to the ground truth, with darker pixels indicating smaller errors.}
    \label{fig:cdd_suppl_comp}
\end{figure*}

\Cref{fig:cdd_suppl_single} shows the comparisons on CDD-11 under four single degradations. In the low-light scene, DirMamba makes the trackside pole easier to distinguish against the hillside. The error maps show smaller residuals along the waterfront facades after dehazing and around the streetlamp after deraining. Desnowing clears the snowflakes from the cityscape, leaving the crane's slender diagonal boom clearly visible against the building behind it. Across the five double-degradation conditions in \Cref{fig:cdd_suppl_comp}, smaller residuals are visible around sign borders under L+H, around balcony posts under L+R, and along shutter slats under L+S. The reduction is also visible along the brick courses under H+R and the facade edge under H+S. For the two triple-degradation conditions, DirMamba retains the pointed window arch under L+H+R and the outlines of the arcade columns under L+H+S.

\section{Single-Task Image Restoration Results}
\label{sec:single_task}

\begin{table}[!t]
\centering
\caption{Single-task desnowing results on SRRS~\cite{JSTASR}.
For each metric, {\setlength{\fboxsep}{1pt}%
 \colorbox{DirMambaBest}{Red} and
 \colorbox{DirMambaSecond}{Blue}} backgrounds indicate the best and second-best values, respectively.}
\label{tab:single-task-srrs}

\normalsize
\setlength{\tabcolsep}{4pt}
\renewcommand{\arraystretch}{1.15}
\begin{tabularx}{\columnwidth}{
    l
    >{\raggedright\arraybackslash}X
    cc
}
\toprule
\textbf{Method} & \textbf{Venue} & \textbf{PSNR} $\uparrow$ & \textbf{SSIM} $\uparrow$ \\
\midrule
DesnowNet~\cite{DsnowNet} & TIP'18    & 20.38             & 0.84             \\
JSTASR~\cite{JSTASR} & ECCV'20         & 25.82             & 0.89             \\
HDCW-Net~\cite{hdcwnet} & ICCV'21      & 27.78             & 0.92             \\
MSP-Former~\cite{mspformer} & ICASSP'23  & 30.76             & \dirsecond{0.95} \\
FocalNet~\cite{focalnet} & ICCV'23     & 31.34             & \dirbest{0.98}   \\
ConvIR-B~\cite{convir} & PAMI'24         & 32.39             & \dirbest{0.98}   \\
MT-L V2~\cite{MTLV2} & PAMI'25          & 32.55             & \dirbest{0.98}   \\
LAformer-T~\cite{laformer} & ECCV'26         & 32.24 & \dirbest{0.98}   \\
VIVNet-B~\cite{vivnet} & PAMI'26         & 33.05 & \dirbest{0.98}   \\
StarIR-B~\cite{starIR} & PAMI'26         & \dirsecond{33.09} & \dirbest{0.98}   \\
\midrule
\textbf{DirMamba} & -      & \dirbest{33.81}   & \dirbest{0.98}   \\
\bottomrule
\end{tabularx}
\end{table}

\textbf{Comparison on Image Dehazing.}
Following the experimental setup of VIVNet~\cite{vivnet}, we evaluate DirMamba on Haze4K~\cite{haze4k} for single-task image dehazing. \Cref{tab:haze4k} shows that DirMamba achieves the highest PSNR of 38.63\,dB. Its PSNR exceeds the second-best result of 36.43\,dB from VIVNet-L~\cite{vivnet} by 2.20\,dB. DirMamba improves PSNR by 2.75\,dB over WDMamba~\cite{WDMamba}, another Mamba-based dehazing method. \Cref{fig:haze4k_suppl} shows that DirMamba reduces haze, making local texture details and background contours.

\textbf{Comparison on Image Desnowing.}
We train DirMamba for snow removal on SRRS~\cite{JSTASR}, using the data splits and evaluation protocol of VIVNet~\cite{vivnet}. As shown in \Cref{tab:single-task-srrs}, DirMamba reaches 33.81\,dB in PSNR, 0.72\,dB above the second-best result of 33.09\,dB from StarIR-B~\cite{starIR}. Compared with MSP-Former~\cite{mspformer}, a method designed for single-image desnowing, DirMamba gains 3.05\,dB in PSNR. \Cref{fig:srrs_suppl} shows that DirMamba removes visible snowflakes while preserving fine textures and the continuity of background contours.

\begin{table}[!t]
\centering
\caption{Single-task deraining results on DID-Data~\cite{DID}. For each metric, {\setlength{\fboxsep}{1pt}%
 \colorbox{DirMambaBest}{Red} and
 \colorbox{DirMambaSecond}{Blue}} backgrounds indicate the best and second-best values, respectively.}
\label{tab:single-task-did}

\normalsize
\setlength{\tabcolsep}{8pt}
\renewcommand{\arraystretch}{1.15}
\begin{tabularx}{\columnwidth}{
    >{\raggedright\arraybackslash}X lcc
}
\toprule
\textbf{Method} & \textbf{Venue} & \textbf{PSNR} $\uparrow$ & \textbf{SSIM} $\uparrow$ \\
\midrule
IDT~\cite{idt}  & PAMI'23     & 34.89             & 0.9623             \\
Restormer~\cite{restormer}  & CVPR'22      & 35.29             & 0.9641             \\
DRSformer~\cite{DRSformer} & CVPR'23      & 35.35             & 0.9646             \\
FADformer~\cite{FADformer}  & ECCV'24    & 35.48             & 0.9657             \\
FourierMamba~\cite{fouriermamba} & ICML'25  & 35.49             & 0.9659 \\
Regformer~\cite{regformer} & TMM'26           & 35.43  & 0.9651   \\
PW-FNet-L~\cite{pwfnet}  & TIP'26         & 35.54  & \dirsecond{0.9663}   \\
VIVNet-B~\cite{vivnet}   & PAMI'26        & 35.57  & \dirsecond{0.9663}   \\
MPHM~\cite{mphm}   & AAAI'26        & \dirsecond{35.65}  & 0.9662   \\
\midrule
\textbf{DirMamba}   & -             & \dirbest{35.76}    & \dirbest{0.9679}           \\
\bottomrule
\end{tabularx}
\end{table}

\textbf{Comparison on Image Deraining.}
We evaluate our model on the widely used synthetic DID-Data~\cite{DID} dataset for image deraining. Following prior work~\cite{DRSformer,vivnet}, evaluation metrics are computed on the Y channel of the YCbCr color space. As shown in \Cref{tab:single-task-did}, DirMamba achieves the highest PSNR and SSIM, at 35.76\,dB and 0.9679, respectively. Its PSNR is 0.11\,dB above the second-best result of 35.65\,dB from MPHM~\cite{mphm}. DirMamba also outperforms FourierMamba~\cite{fouriermamba}, another Mamba-based deraining method, by 0.27\,dB in PSNR. Its SSIM is 0.0016 higher than the second-best score, indicating a closer match to the structure of the clean reference on the Y channel. \Cref{fig:did_suppl} shows that DirMamba suppresses rain streaks
while preserving scene structure.

\textbf{Comparison on Low-Light Image Enhancement.}
Following prior work~\cite{retinexformer,vivnet}, we evaluate DirMamba on the standard test split of LOL-v2-S~\cite{lolv2s} for low-light enhancement. We reduce the base channel width from 48 to 32 and set the stage depths in both the encoder and decoder to $[3,2,2]$ DirBlocks, from finest to coarsest scale. As shown in \Cref{tab:single-task-lolv2s}, DirMamba achieves the highest PSNR and SSIM, at 26.31\,dB and 0.953, respectively. Its PSNR exceeds the second-best result of 26.03\,dB from TPCNet~\cite{tpcnet} by 0.28\,dB. Compared with MambaLLIE~\cite{mamballie}, another Mamba-based method for low-light enhancement, DirMamba gains 0.44\,dB in PSNR and 0.013 in SSIM, indicating closer agreement with the well-lit references in both pixel values and image structure. \Cref{fig:lolv2s_suppl} shows that DirMamba improves visibility in underexposed regions while retaining fine details.

\newpage
\begin{table}[H]
\centering
\caption{Single-task low-light enhancement results on LOL-V2-S~\cite{lolv2s}.
For each metric, {\setlength{\fboxsep}{1pt}%
\colorbox{DirMambaBest}{Red} and
\colorbox{DirMambaSecond}{Blue}} backgrounds indicate the best and
second-best values, respectively.}
\label{tab:single-task-lolv2s}
\normalsize
\setlength{\tabcolsep}{5pt}
\renewcommand{\arraystretch}{1.15}
\begin{tabularx}{\columnwidth}{@{}
    >{\raggedright\arraybackslash}X
    >{\centering\arraybackslash}p{0.21\columnwidth}
    *{2}{>{\centering\arraybackslash}p{0.16\columnwidth}}
}
\toprule
\textbf{Method} & \textbf{Venue} & \textbf{PSNR} $\uparrow$ & \textbf{SSIM} $\uparrow$ \\
\midrule
SNR-Aware~\cite{snraware} & CVPR'22    & 24.14             & 0.928             \\
FourLLIE~\cite{fourllie} & MM'23    & 24.65             & 0.919             \\
Retinexformer~\cite{retinexformer} & ICCV'23    & 25.67             & 0.930             \\
MambaIR~\cite{mambairv1}           & ECCV'24    & 25.55             & 0.929             \\
MambaLLIE~\cite{mamballie}        & NeurIPS'24 & 25.87             & 0.940             \\
CWNet~\cite{cwnet}            & ICCV'25         & 25.50          & 0.936 \\
CIDNet~\cite{cidnet}            & CVPR'25         & 25.71          & 0.942 \\
VIVNet-T~\cite{vivnet}            & PAMI'26    & 26.01 & \dirsecond{0.948} \\
TPCNet~\cite{tpcnet}            & ECCV'26    & \dirsecond{26.03} & 0.943 \\
\midrule
\textbf{DirMamba}                 & --         & \dirbest{26.31}   & \dirbest{0.953}   \\
\bottomrule
\end{tabularx}
\end{table}

\newpage

\newpage

\clearpage

\newpage

\newpage

\newpage
\begingroup
\captionsetup{hypcap=false}
\begin{figure*}[p]
    \vspace{-12pt}
    \centering
    \captionsetup{justification=raggedright,singlelinecheck=false,skip=4pt}
    \includegraphics[width=\textwidth]{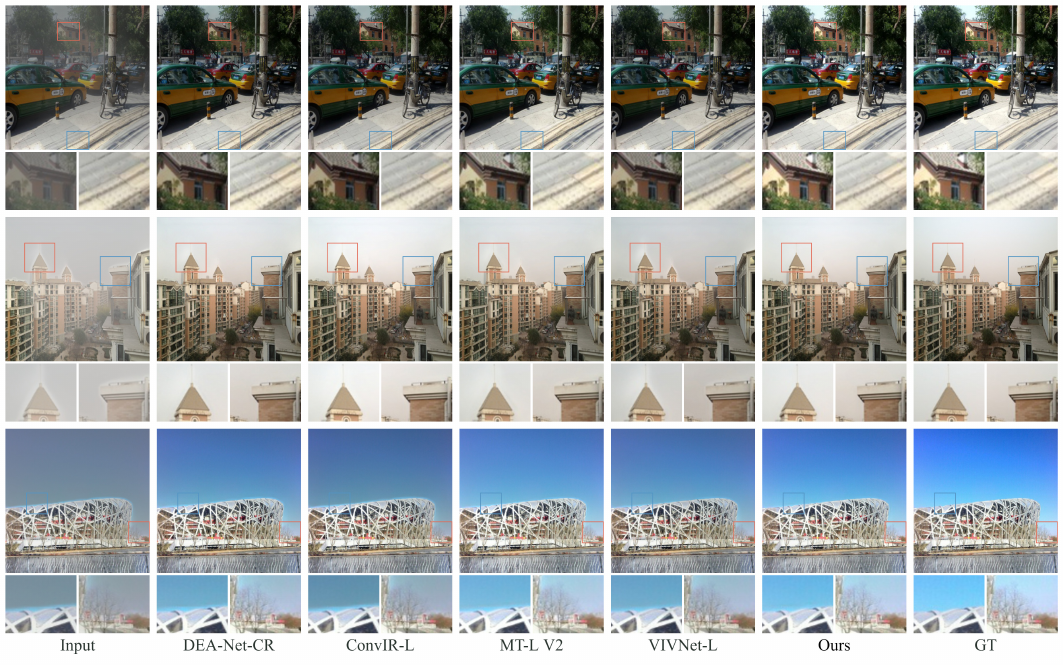}
    \caption{Qualitative comparisons for single-task image dehazing on Haze4K. In the bottom row, DirMamba reduces haze around the stadium, making the curved roofline more distinct against the sky.}
    \label{fig:haze4k_suppl}

    \includegraphics[width=\textwidth]{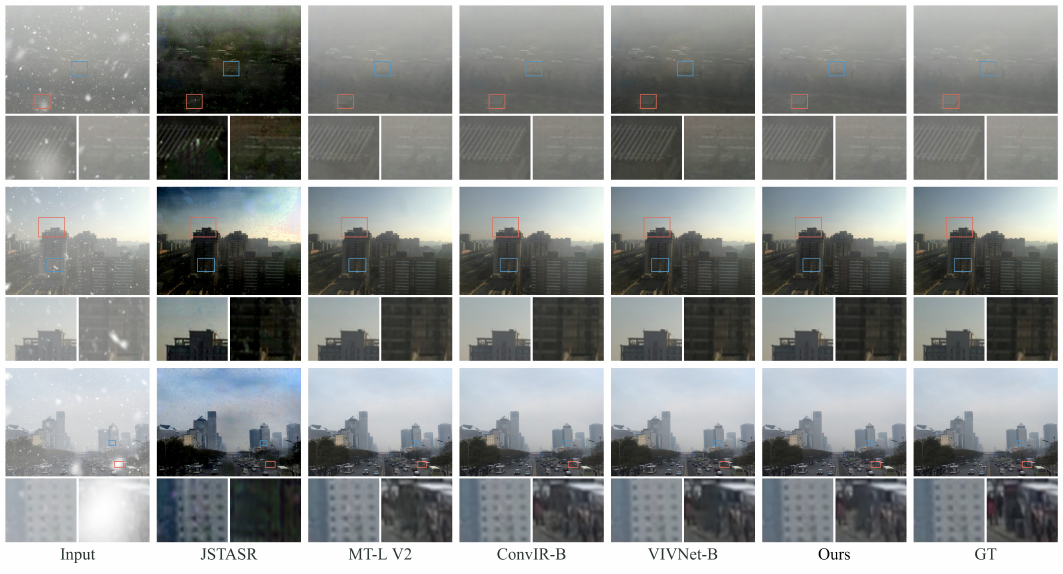}
    \caption{Qualitative comparisons for single-task image desnowing on SRRS. In the middle row, DirMamba removes visible snowflakes while preserving the rooftop silhouette and the horizontal bands on the building facade.}
    \label{fig:srrs_suppl}
\end{figure*}
\endgroup

\newpage
\begingroup
\captionsetup{hypcap=false}
\begin{figure*}[p]
    \vspace{-12pt}
    \centering
    \captionsetup{justification=raggedright,singlelinecheck=false,skip=4pt}
    \includegraphics[width=0.92\textwidth]{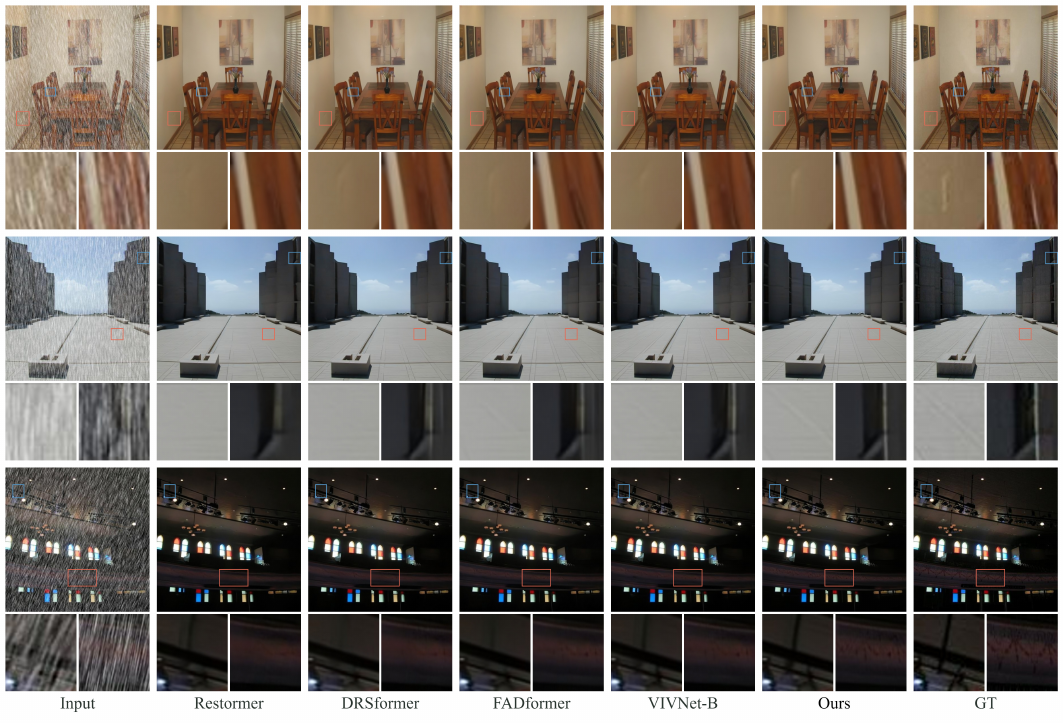}
    \caption{Qualitative comparisons for single-task image deraining on DID-Data. In the middle row, DirMamba suppresses rain streaks while retaining the pavement seams and the vertical edge of the building.}
    \label{fig:did_suppl}

    \includegraphics[width=0.92\textwidth]{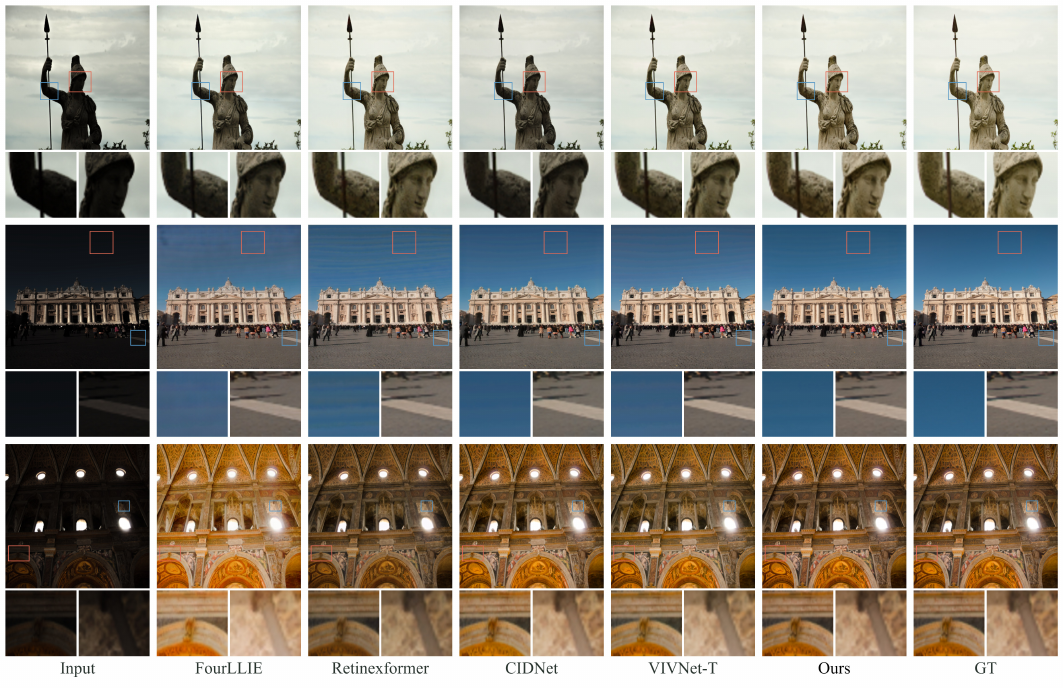}
    \caption{Qualitative comparisons for single-task low-light enhancement on LOL-v2-S. In the top row, DirMamba brightens the statue, revealing its facial features and the surface texture of its raised arm while keeping the arm's outline distinct against the sky.}
    \label{fig:lolv2s_suppl}
\end{figure*}
\endgroup

\end{document}